%% file: fwem.tex
\pdfoutput=1

\documentclass{article}

\usepackage{microtype}
\usepackage{graphicx}
\usepackage{subcaption}
\usepackage{booktabs} 

\usepackage{hyperref}
\usepackage{xurl}

\usepackage[preprint]{icml2027}
\usepackage{amsmath}
\usepackage{amssymb}
\usepackage{mathtools}
\usepackage{amsthm}
\usepackage{bm}

\input{math_commands}

\input{tables/stages-table-setup}

\theoremstyle{plain}

\theoremstyle{definition}

\theoremstyle{remark}

\icmltitlerunning{Fast Weight External Memory}

\begin{document}

\twocolumn[
  \icmltitle{Fast Weight External Memory}



  \icmlsetsymbol{equal}{*}

  \begin{icmlauthorlist}
    \icmlauthor{Samuel Yuan}{equal,mit}
    \icmlauthor{Hongning Wang}{equal,mit}
    \icmlauthor{Kaku Benti}{equal,mit}
  \end{icmlauthorlist}

  \icmlaffiliation{mit}{MIT, Cambridge, MA, USA}

  \icmlcorrespondingauthor{Samuel Yuan}{sdkyuan@mit.edu}
  \icmlcorrespondingauthor{Hongning Wang}{hongning@mit.edu}
  \icmlcorrespondingauthor{Kaku Benti}{kfbenti@mit.edu}

  \icmlkeywords{Neural Memory Modules, Continual Learning, Fast Weight External Memory, Fast Weight Programmer, Long-context}

  \vskip 0.3in
]



\printAffiliationsAndNotice{\icmlEqualContribution}

\begin{abstract}
  Language models memorize vast amounts of world knowledge in their parameters during training. Yet they cannot form new memories or learn continually from experience. We propose a method for augmenting pretrained language models with an external neural memory via fast weight programming. Experiments on long-context benchmarks show that our fast weight memory allows fixed-window language models to recall evicted information across long horizons without test-time gradients, enabling efficient, constant-memory inference. We openly release our code and weights at \url{https://github.com/sdkyuanpanda/FWEM}.
\end{abstract}

\section{Introduction}

\input{sections/introduction}

\section{Fast Weight External Memory}

\input{sections/methods.tex}

\section{Experiments}

\input{sections/results.tex}

\section{Related Work}
\label{sec:rel_work}

\input{sections/related_work.tex}

\section{Discussion}

\input{sections/discussion.tex}

\section{Conclusion}

\input{sections/conclusion.tex}
\section*{Acknowledgements}



\input{sections/acknowledgements}

\section*{AI Use Statement}


\input{sections/ai_acknowledge}

\section*{Impact Statement}

\input{sections/impact_statement}





\bibliography{fwem}
\bibliographystyle{icml2027}

\newpage
\appendix
\onecolumn

\raggedbottom
\renewcommand{\topfraction}{0.9}
\renewcommand{\bottomfraction}{0.8}
\renewcommand{\textfraction}{0.07}

\section{Frequently Asked Questions}
\label{app:faq}

\input{sections/appendix/faq}

\section{Additional Training Details}
\label{app:training}

\input{sections/appendix/training}

\section{Additional Evaluation Details}
\label{app:aed}

\input{sections/appendix/adtl_eval_detail}

\section{Extended Results}
\label{app:er}

\input{sections/appendix/extend_res}

\section{Additional Interpretability}
\label{app:ai}

\input{sections/appendix/more_interp}


\end{document}

%% file: math_commands.tex
\usepackage{amsmath,amsfonts,bm}

\def\eqref#1{equation~\ref{#1}}

\def\1{\bm{1}}

\DeclareMathAlphabet{\mathsfit}{\encodingdefault}{\sfdefault}{m}{sl}
\SetMathAlphabet{\mathsfit}{bold}{\encodingdefault}{\sfdefault}{bx}{n}



%% file: tables/stages-table-setup.tex
\newcommand{\stagetextweight}{m}     
\newcommand{\stagetitleweight}{mb}   

\usepackage{amsmath}
\usepackage{array,xcolor}
\usepackage[most]{tcolorbox}

\let\stagesavedsf\sfdefault
\renewcommand{\sfdefault}{lmss}
\usepackage{sansmath}
\let\sfdefault\stagesavedsf

\pdfmapfile{+fonts/gsans.map}
\DeclareFontFamily{T1}{gsans}{}
\DeclareFontShape{T1}{gsans}{m}{n}{<-> fonts/gsans-regular-t1}{}     
\DeclareFontShape{T1}{gsans}{mb}{n}{<-> fonts/gsans-medium-t1}{}     
\DeclareFontShape{T1}{gsans}{sb}{n}{<-> fonts/gsans-semibold-t1}{}   
\DeclareFontShape{T1}{gsans}{b}{n}{<-> fonts/gsans-bold-t1}{}        
\DeclareFontShape{T1}{gsans}{bx}{n}{<-> ssub * gsans/b/n}{}
\newcommand{\gsans}{\fontencoding{T1}\fontfamily{gsans}\fontseries{\stagetextweight}\selectfont}

\definecolor{memtok}{HTML}{FFCFCF}      
\definecolor{inloss}{HTML}{D2E3FC}      
\definecolor{rolecolor}{HTML}{767B84}   
\definecolor{stagecanvas}{HTML}{F8F9FC} 
\definecolor{stagerule}{HTML}{5F6368}   
\definecolor{stageink}{HTML}{202124}    

\newcommand{\chipstrut}{\rule[-0.72ex]{0pt}{2.6ex}}
\newcommand{\chip}[2]{\tcbox[on line, colback=#1, colframe=#1, boxrule=0pt, arc=2.4pt,
  boxsep=0pt, left=2.5pt, right=2.5pt, top=0.9pt, bottom=0.9pt]{\chipstrut #2}}
\DeclareRobustCommand{\memtok}[1]{\ifmmode\mbox{\chip{memtok}{$#1$}}\else\chip{memtok}{#1}\fi}
\DeclareRobustCommand{\inloss}[1]{\ifmmode\mbox{\chip{inloss}{$#1$}}\else\chip{inloss}{#1}\fi}

\newcommand{\inmemory}[1]{#1}           
\newcommand{\stagehdr}[1]{{\fontsize{8.0}{10}\selectfont\fontseries{m}\selectfont\textcolor{rolecolor}{#1}}}
\newcommand{\rolefont}{\fontsize{7.7}{10}\selectfont\fontseries{m}\selectfont}
\newcommand{\role}[1]{{\rolefont\textcolor{rolecolor}{#1:}}}
\newcommand{\memrole}[1]{\role{#1}}
\newcommand{\stagename}[1]{{\fontsize{8.8}{10.5}\selectfont\fontseries{\stagetitleweight}\selectfont\textcolor{stageink}{#1}}}
\newcommand{\stagecell}[2]{\raisebox{0pt}[0pt][0pt]{\parbox[t]{\stagecolw}{\raggedright
  {\fontsize{7.3}{9.2}\selectfont\fontseries{m}\selectfont\textcolor{rolecolor}{#1}}\\[2.2pt]
  \stagename{#2}}}}
\newcommand{\stagehdrruleline}{\noalign{\vskip 3.5pt{\color{stagerule}\hrule height 0.55pt}\vskip 5.5pt}}
\newcommand{\stageruleline}{\noalign{\vskip 8.5pt{\color{stagerule}\hrule height 0.55pt}\vskip 5.5pt}}
\newcommand{\stagebotruleline}{\noalign{\vskip 8.5pt{\color{stagerule}\hrule height 0.55pt}}}

\newtcolorbox{stagebox}{
  enhanced,
  arc=11pt,
  boxrule=0pt,
  colframe=stagecanvas,
  colback=stagecanvas,
  left=12pt, right=12pt, top=4pt, bottom=7pt,
  fontupper=\small\gsans\sansmath\color{stageink},
}
\newlength{\stagecolw}   
\newlength{\rolewidth}   

\DeclareMathSizes{7.1}{7.1}{5}{5}
\DeclareMathSizes{7.4}{7.4}{5}{5}

%% file: sections/introduction.tex
In-context learning has made language models remarkably adaptable at inference time \citep{brown2020languagemodelsfewshotlearners}. But adaptation is not memory. Unlike large language models (LLMs), whose weights are static at deployment, the brain forms new memories by continually modifying its own synapses \citep{kandel2001molecular}. We learn constantly from experience and are not bound by a fixed context window. How can we build language models that do the same?


Learning from experience during inference is the goal of continual learning and remains unsolved in the LLM era. Neural networks trained on new data overwrite prior knowledge, a phenomenon known as ``catastrophic forgetting'' \citep{mccloskey1989catastrophic, french1999catastrophic}, and gradually lose plasticity under backpropagation \citep{dohare2024loss}. Overcoming these limitations could enable AI systems that continuously improve through real-world interaction.

\input{figures/qualitative_card}

\input{figures/mem_arch}

One direct remedy is continual fine-tuning \citep{kirkpatrick2017overcoming, lin2025continual, shenfeld2026self}. But the gradient updates involved are costly, data-inefficient, and remain vulnerable to the same forgetting and plasticity loss. Agentic memory stores experience as text outside the model \citep{packer2023memgpt, chhikara2025mem0} and gives models retrieval tools. Yet external storage is disconnected from static model weights, imposing empirical and theoretical limitations \citep{weller2026theoreticallimitationsembeddingbasedretrieval}. Recent work on test-time training \citep{sun2020test, tandon2025ttte2e} and neural memory \citep{behrouz2025titans, cho2026mone} either updates weights through test-time gradients, relies on fixed linear update rules \citep{lei2026deltamem}, or uses hypernetworks \citep{charakorn2026doc} to modify the base model directly. However, test-time backpropagation remains costly and brittle, and fixed linear rules limit expressivity. In addition, directly updating the base model's weights conflicts with Complementary Learning Systems (CLS) theory \citep{mcclelland1995there, kumaran2016learning}, which posits that balancing stability and plasticity should separate slow, structured representations from fast-learning memory.

We draw inspiration for our approach from three lines of research. First, injecting custom tokens into a language model's input space is a scalable mechanism to incorporate external information without modifying model weights \citep{li2021prefixtuningoptimizingcontinuousprompts, liu2023visualinstructiontuning, eyuboglu2026cartridges}. Second, neural networks can perform fast weight-space edits to other models without gradient-based optimizers \citep{schmidhuber1992learning, ba2016using, takehi2026sparks}. Third, language models' internal representations and outputs can signal when context is missing and when external retrieval is needed \citep{he-etal-2021-efficient, asai2024selfrag, zhang2026recursive}.

In this paper, we propose Fast Weight External Memory (FWEM). Building on CLS and the observations above, we attach a fixed-size external memory network that supplies a pretrained language model with query-dependent ``memory tokens'' carrying information about evicted context. The memory network's weights are fast weights written by the language model itself through a learned head and read through a learned gate. Critically, we fuse both memory writes and reads with the language model's forward pass to minimize overhead and avoid test-time gradients. Paired with a small, fixed context window on the language model, FWEM writes overflowing context to memory as it is evicted, keeping GPU memory constant.

FWEM is conceptually simple and can be attached to any existing language model without altering its architecture. As FWEM bounds the KV cache and decouples per-user memories from a shared backbone, it is naturally suited for local and personalized deployment. Our experiments on long-context benchmarks suggest that FWEM allows fixed-window models to recall evicted information at constant memory, outperforming streaming, summarization, and prior fixed-state neural memory baselines, while using only forward passes. Together, these findings point to fast weight external memory as a promising direction toward efficient long-context inference and continual learning.

%% file: figures/qualitative_card.tex
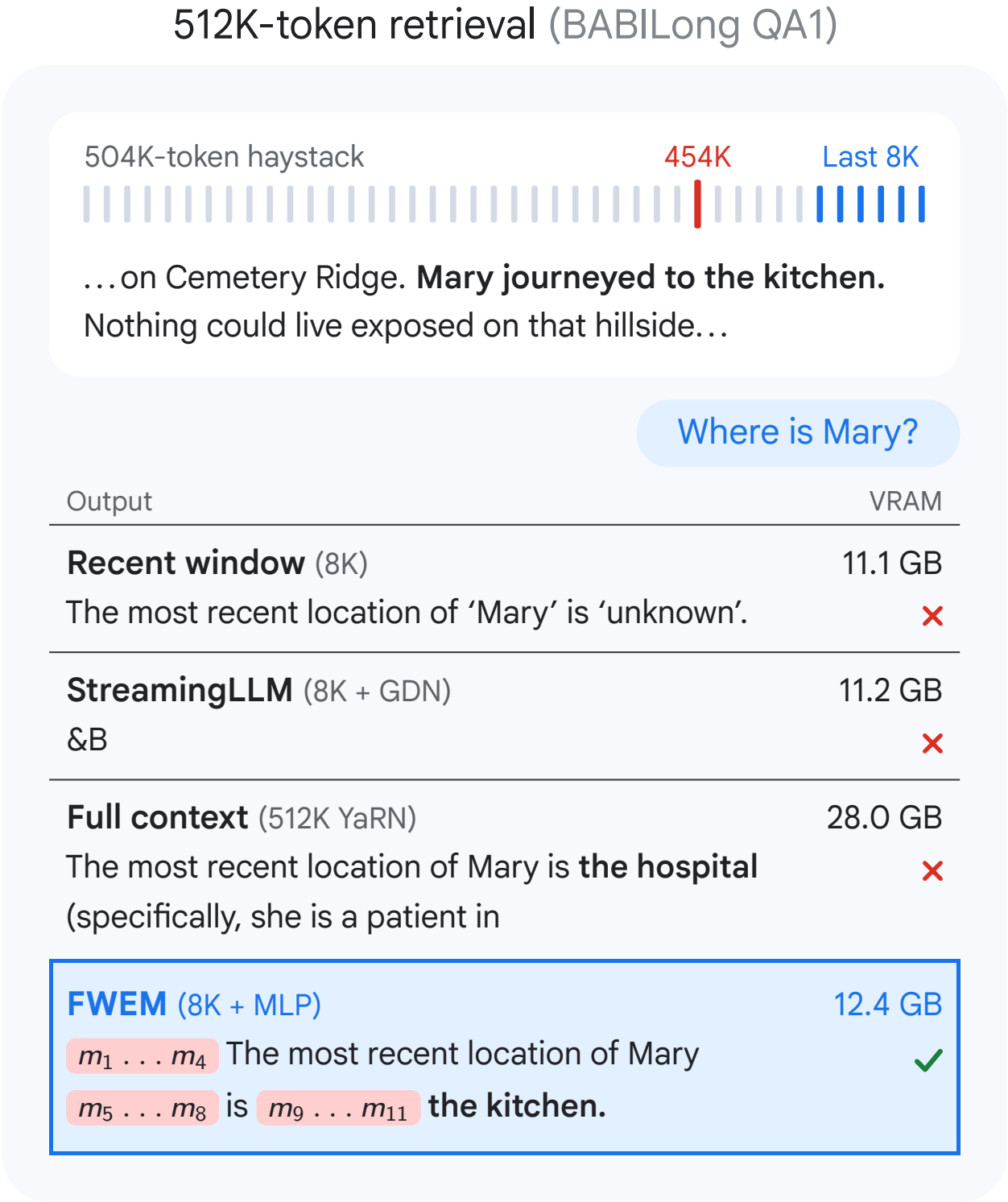
\begin{figure}[!t]
\centering
\begingroup
\definecolor{qcanvas}{HTML}{F8F9FC}     
\definecolor{qblack}{HTML}{202124}      
\definecolor{qmuted}{HTML}{5F6368}      
\definecolor{qgrey}{HTML}{80868B}       
\definecolor{qline}{HTML}{3C4043}       
\definecolor{qtick}{HTML}{D4DAE5}       
\definecolor{qblue}{HTML}{1A73E8}       
\definecolor{qbluebg}{HTML}{E3F0FF}     
\definecolor{qpink}{HTML}{FFCFCF}       
\definecolor{qred}{HTML}{D93025}        
\definecolor{qgreen}{HTML}{188038}      

\newcommand{\qrulew}{0.4pt}             
\newcommand{\qboxrulew}{0.95pt}         
\newcommand{\qpad}{11pt}                
\newcommand{\qtitlegap}{4pt}            
\newcommand{\qbarskip}{2.8pt}           
\newcommand{\qbubabove}{5.5pt}          
\newcommand{\qbubbelow}{4.2pt}          
\newcommand{\qhdrrule}{1.8pt}           
\newcommand{\qrowgap}{3.2pt}            
\newcommand{\qcapgap}{7pt}              
\newcommand{\qleftcol}{2.32in}          
\newcommand{\qvramcol}{0.44in}          

\newcommand{\qmemchip}[1]{\tcbox[on line, colback=qpink, colframe=qpink, boxrule=0pt, arc=2.2pt,
  boxsep=0pt, left=2.4pt, right=2.4pt, top=0.6pt, bottom=0.6pt]{%
  \rule[-0.38ex]{0pt}{1.8ex}\fontsize{7.1}{8.5}\selectfont\gsans\sansmath\textcolor{qblack}{$#1$}}}
\newcommand{\qpromptbubble}[1]{%
  \noindent\hfill\tcbox[on line, colback=qbluebg, colframe=qbluebg, boxrule=0pt, arc=7.5pt,
    boxsep=0pt, left=9.5pt, right=9.5pt, top=3.8pt, bottom=3.8pt]{%
    \fontsize{8.1}{9.6}\selectfont\gsans\fontseries{m}\selectfont\textcolor{qblue}{#1}}}
\newcommand{\qchk}{\tikz[baseline=-0.35ex]{%
  \draw[qgreen, line width=1.15pt, line cap=round, line join=round] (0,0.4ex) -- (0.4ex,0) -- (1.15ex,0.9ex);}}
\newcommand{\qcrs}{\tikz[baseline=-0.3ex]{%
  \draw[qred, line width=1.0pt, line cap=round] (0,0.08ex) -- (0.78ex,0.86ex) (0,0.86ex) -- (0.78ex,0.08ex);}}
\newcommand{\qrowrule}{\par\vspace{\qrowgap}{\color{qline}\hrule height \qrulew}\vspace{\qrowgap}}

\newcommand{\qrow}[4]{%
  \noindent\hspace*{4pt}\begin{tabular}{@{}>{\raggedright\arraybackslash}p{\qleftcol}@{\hspace{5pt}}>{\raggedleft\arraybackslash}p{\dimexpr\linewidth-\qleftcol-13pt\relax}@{}}
  {\fontsize{7.7}{9.3}\selectfont\fontseries{sb}\selectfont\textcolor{qblack}{#1}
   {\fontsize{6.9}{9.3}\selectfont\fontseries{m}\selectfont\textcolor{qmuted}{(#2)}}}\newline
  {\fontsize{7.4}{9.8}\selectfont\textcolor{qblack}{#3}} &
  \parbox[t]{\qvramcol}{\raggedleft{\fontsize{7.5}{9.3}\selectfont\fontseries{m}\selectfont\textcolor{qblack}{#4}}\\[2.0pt]\qcrs}
  \end{tabular}}

{\centering{\fontsize{9.5}{11.0}\selectfont\gsans\fontseries{m}\selectfont\textcolor{qblack}{512K-token retrieval}~\textcolor{qgrey}{(BABILong QA1)}}\par}\vspace{\qtitlegap}

\begin{tcolorbox}[
  enhanced,
  width=\linewidth,
  colback=qcanvas,
  colframe=qcanvas,
  boxrule=0pt,
  arc=11pt,
  boxsep=0pt,
  left=\qpad, right=\qpad, top=\qpad, bottom=\qpad,
  before skip=0pt, after skip=0pt,
  fontupper=\footnotesize\linespread{1.15}\selectfont\gsans\sansmath\color{qblack},
]
\begin{tcolorbox}[
  enhanced,
  width=\linewidth,
  colback=white,
  colframe=white,
  boxrule=0pt,
  arc=7pt,
  boxsep=0pt,
  left=8pt, right=8pt, top=7.5pt, bottom=7.5pt,
  before skip=0pt, after skip=\qbubabove,
]
\noindent\begin{tikzpicture}
  \pgfmathsetmacro{\W}{2.702}
  \pgfmathsetmacro{\step}{\W/41}
  \foreach \i in {0,...,41} {
    \pgfmathsetmacro{\x}{\i*\step}
    \ifnum\i=30
      \fill[qred, rounded corners=0.55pt] (\x in - 0.78pt, -1.4pt) rectangle (\x in + 0.78pt, 10.0pt);
    \else
      \ifnum\i>35
        \fill[qblue, rounded corners=0.5pt] (\x in - 0.72pt, 0pt) rectangle (\x in + 0.72pt, 8.6pt);
      \else
        \fill[qtick, rounded corners=0.5pt] (\x in - 0.72pt, 0pt) rectangle (\x in + 0.72pt, 8.6pt);
      \fi
    \fi
  }
  \pgfmathsetmacro{\xneedle}{30*\step}
  \pgfmathsetmacro{\xblue}{38.5*\step}
  \node[anchor=base west, inner sep=0pt, font=\fontsize{6.8}{8}\selectfont\gsans\fontseries{m}\selectfont\color{qmuted}] at (-0.72pt, 13.0pt) {504K-token haystack};
  \node[anchor=base, inner sep=0pt, font=\fontsize{6.8}{8}\selectfont\gsans\fontseries{m}\selectfont\color{qred}] at (\xneedle in, 13.0pt) {454K};
  \node[anchor=base, inner sep=0pt, font=\fontsize{6.8}{8}\selectfont\gsans\fontseries{m}\selectfont\color{qblue}] at (\xblue in, 13.0pt) {Last 8K};
\end{tikzpicture}\par\vspace{\qbarskip}
{\raggedright\fontsize{7.5}{9.8}\selectfont\textcolor{qblack}{\ldots{}on Cemetery Ridge. {\fontseries{sb}\selectfont Mary journeyed to the kitchen.} Nothing could live exposed on that hillside\ldots{}}\par}
\end{tcolorbox}

\qpromptbubble{Where is Mary?}\par\vspace{\qbubbelow}

\noindent\hspace*{4pt}{\fontsize{6.3}{7.4}\selectfont\fontseries{m}\selectfont\textcolor{qmuted}{Output}}\hfill{\fontsize{6.3}{7.4}\selectfont\fontseries{m}\selectfont\textcolor{qmuted}{VRAM}}\hspace*{4pt}\par\vspace{\qhdrrule}
{\color{qline}\hrule height \qrulew}\vspace{\qrowgap}

\qrow{Recent window}{8K}{The most recent location of `Mary' is `unknown'.}{11.1 GB}
\qrowrule
\qrow{StreamingLLM}{8K + GDN}{\&B}{11.2 GB}
\qrowrule
\qrow{Full context}{512K YaRN}{The most recent location of Mary is {\fontseries{sb}\selectfont the~hospital} (specifically, she is a patient in}{28.0 GB}
\par\vspace{4pt}

\begin{tcolorbox}[
  enhanced,
  width=\linewidth,
  colback=qbluebg,
  colframe=qblue,
  boxrule=\qboxrulew,
  sharp corners,
  boxsep=0pt,
  left=3.05pt, right=3.05pt, top=4.2pt, bottom=4.6pt,
  before skip=0pt, after skip=0pt,
]
\noindent\begin{tabular}{@{}>{\raggedright\arraybackslash}p{\qleftcol}@{\hspace{5pt}}>{\raggedleft\arraybackslash}p{\dimexpr\linewidth-\qleftcol-5pt\relax}@{}}
{\fontsize{7.8}{9.3}\selectfont\fontseries{b}\selectfont\textcolor{qblue}{FWEM}
 {\fontsize{6.9}{9.3}\selectfont\fontseries{m}\selectfont\textcolor{qblue}{(8K + MLP)}}}\newline
\vspace{0.6pt}{\fontsize{7.4}{10.4}\selectfont\textcolor{qblack}{\qmemchip{m_1\dots m_4}\hspace{0.22em}The most recent location of Mary \qmemchip{m_5\dots m_8}\hspace{0.22em}is \mbox{\qmemchip{m_9\dots m_{11}}\hspace{0.22em}{\fontseries{sb}\selectfont the~kitchen.}}}} &
\parbox[t]{\qvramcol}{\raggedleft{\fontsize{7.5}{9.3}\selectfont\fontseries{m}\selectfont\textcolor{qblue}{12.4 GB}}\\[2.8pt]\qchk}
\end{tabular}
\end{tcolorbox}
\end{tcolorbox}
\caption{\textbf{Retrieval beyond the context window.} Verbatim outputs from Qwen3.5-4B (262K native context). 8K-window baselines fail and YaRN-extended 512K context hallucinates. The model with FWEM keeps the same 8K window and reads 11~\protect\memtok{memory tokens} from the MLP store to answer correctly.}
\label{fig:qualitative}
\vspace{-8pt}
\endgroup
\end{figure}

%% file: figures/mem_arch.tex
\begin{figure*}[t]
    \centering
    \includegraphics[width=\textwidth]{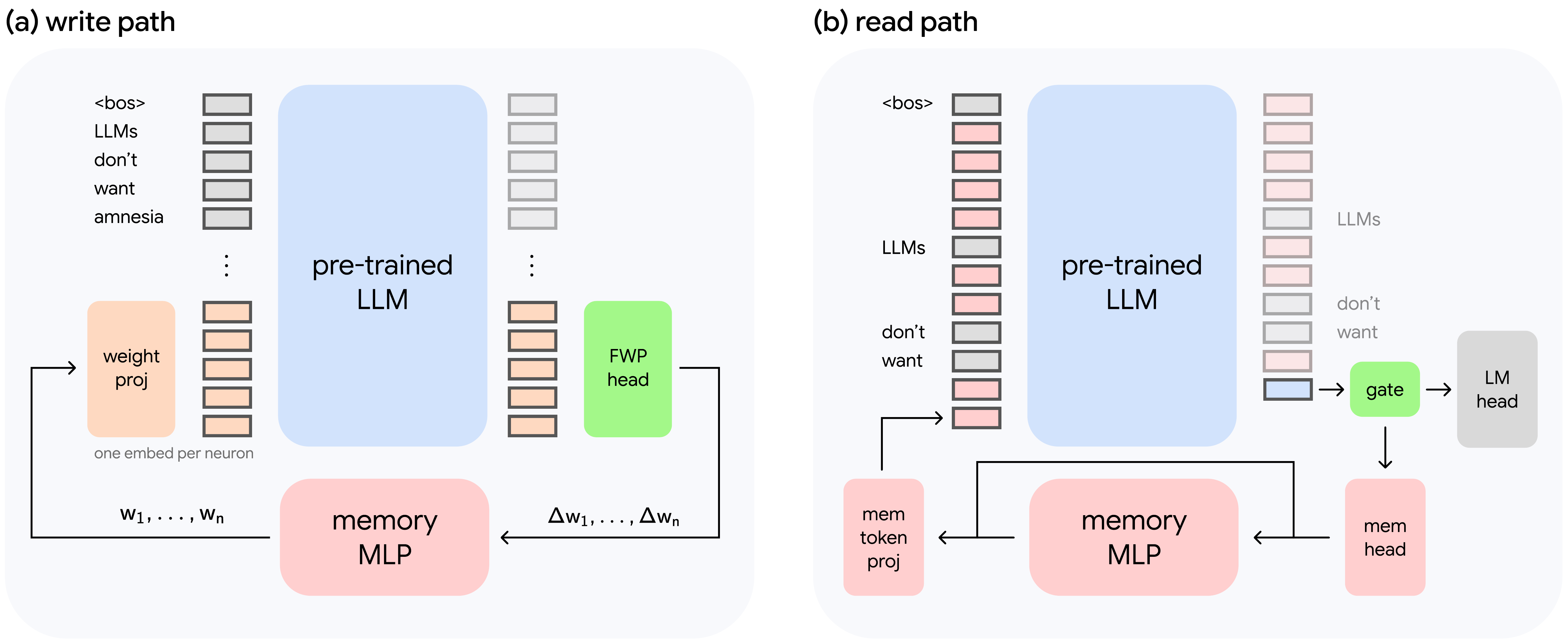}
    \caption{\textbf{Overview of the FWEM architecture.} The write path (a) maps a chunk of context and the memory's weight embeddings to a weight update through the language model and its FWP head. The read path (b) gates each hidden state to either the language model's head or the memory head, which returns a memory token as the next input via a forward pass through the memory MLP.}
    \label{fig:mem_arch}
    \vspace{-8pt}
\end{figure*}

%% file: sections/methods.tex
We can consider FWEM as a dual system of short-term and long-term memory, similar to the two systems of memory in human brains \citep{scoville1957loss, atkinson1968human}. First, the bounded context window acts as short-term interaction memory, offering approximately random access to recent tokens through attention. Second, external memory acts as long-term episodic memory, retaining older context that falls outside the active window.

Figure~\ref{fig:mem_arch} summarizes the architecture of FWEM. The episodic memory is a relatively small network whose weights hold historical context that no longer fits in the context window (Section~\ref{sec:mem}). The language model writes evicted context to these weights (Section~\ref{sec:write_to_mem}) and selectively reads back memory tokens during generation (Section~\ref{sec:read_from_mem}). We also describe practical normalization and initialization (Section~\ref{sec:norm_and_init}), the multi-stage training pipeline (Section~\ref{sec:training}), and inference methodology (Section~\ref{sec:inference}) for FWEM.

\subsection{Memory}
\label{sec:mem}

MLPs are known to hold knowledge and factual associations \citep{geva2021transformer, meng2022locating, garcia2026mlps}. FWEM stores memory in a residual MLP block mapping an input $x \in \mathbb{R}^d$ to $x + \mathrm{MLP}(x)$, where
\begin{equation}
    \mathrm{MLP}(x) = W^M_2\, \mathrm{GELU}(W^M_1 x),
\end{equation}
with $W^M_1 \in \mathbb{R}^{n \times d}$ and $W^M_2 \in \mathbb{R}^{d \times n}$. Here $d$ is the hidden size of the language model and $n$ is the number of hidden neurons. We use $d = 2{,}560$ and $n = 4d = 10{,}240$.

These MLP weights are fast weights \citep{schmidhuber1992learning} updated by an output head after a single forward pass of the language model (Section~\ref{sec:write_to_mem}). Neuron $i$ reads its input through row $i$ of $W_1^M$ and writes its output through column $i$ of $W_2^M$. We denote their concatenation $w_i \in \mathbb{R}^{2d}$.

\subsection{Writing to Memory}
\label{sec:write_to_mem}

A write stores a chunk of context $(c_1, \dots, c_L)$ in the external memory network. Motivated by agentic capabilities of language models, we believe a language model's hidden states reflect what context to retain \citep{andreas-2022-language, shao2026context}. A learned head residually writes to the memory network in a single forward pass of the language model, conditioned on the existing memory weights and the evicted chunk.

\subsubsection{Weight Embeddings}

 A two-layer MLP $\mathrm{WeightProj}: \mathbb{R}^{2d} \to \mathbb{R}^d$ shared by all neurons maps the weights $w_i$ of neuron $i$ to the input space of the language model. We refer to the output $e_1, \dots, e_n$ as weight embeddings. The language model processes the chunk to be evicted followed by the weight embeddings, $(c_1, \dots, c_L, e_1, \dots, e_n)$. Denote its final-layer hidden state at $e_i$ by $z_i \in \mathbb{R}^d$. Since the language model is causal, $z_i$ depends on the whole chunk and earlier weight embeddings.

\subsubsection{Fast Weight Programmer Head}

The fast weight programmer (FWP) head \citep{hinton1987using, schmidhuber1992learning, ba2016using} maps the final-layer hidden states $z_i$ to one update vector per neuron,
\begin{equation}
    (\Delta w_1, \dots, \Delta w_n) = \mathrm{FWP}(z_1, \dots, z_n).
\end{equation}
The first half of $\Delta w_i \in \mathbb{R}^{2d}$ is row $i$ of $\Delta W^M_1$ and its second half is column $i$ of $\Delta W^M_2$. The write is residual:
\begin{align}
    & W^M_1 \leftarrow W^M_1 + \Delta W^M_1, \\
    & W^M_2 \leftarrow W^M_2 + \Delta W^M_2.
\end{align}
The FWP head consists of two Transformer layers followed by an output projection. Each layer applies multi-head full self-attention with 20 heads over the $n$ hidden states and a SwiGLU feedforward network \citep{shazeer2020glu}. The output projection is a two-layer MLP from $\mathbb{R}^d$ to $\mathbb{R}^{2d}$. The FWP head allows each neuron to attend to all the others before forming the update.

\subsection{Reading from Memory}
\label{sec:read_from_mem}

\input{tables/stages-table}

A read emits memory tokens that provide contextually dependent stored information to the language model. 
We follow token-space conditioning methods \citep{li2021prefixtuningoptimizingcontinuousprompts, liu2023visualinstructiontuning, eyuboglu2026cartridges} and fuse reading directly into autoregressive generation. At each step, a learned gate on the model's last hidden state selects between a ``memory token'' and a text token, naturally supporting variable-length and context-dependent iterative retrieval.

\subsubsection{Gate}

Let $h_t \in \mathbb{R}^d$ denote the final-layer hidden state of the language model at position $t$. The gate is a linear classifier,
\begin{equation}
    g_t = \sigma(s_t), \quad s_t = W^G h_t + b^G,
\end{equation}
with $W^G \in \mathbb{R}^{1 \times d}$ and $b^G \in \mathbb{R}$. When $s_t < \tau$ (default $\tau = 0$), the next token is sampled from the language model's output head as usual; otherwise, $h_t$ is routed to the memory head. The gate is intended to activate when the language model is uncertain and looks to recall episodic memory.

\subsubsection{Memory Tokens}

A memory query head maps the hidden state to a query, which is passed through the memory MLP and projected into the language model's input space,
\begin{align}
    q_t & = W^Q h_t, \\
    m_t & = W^P (q_t + \mathrm{MLP}(q_t)),
\end{align}
with $W^Q, W^P \in \mathbb{R}^{d \times d}$. We refer to $m_t \in \mathbb{R}^d$ as a memory token, which is the next input of the language model in place of a text token. We allow at most 64 consecutive reads and 128 total reads per answer. With an empty memory, $\mathrm{MLP}(q_t) = 0$ and the memory token is a linear map of the hidden state, as in latent reasoning \citep{hao2025training}.

\subsection{Normalization and Initialization}
\label{sec:norm_and_init}


The inputs of the memory MLP, weight projection, FWP head, gate, and memory head are normalized to unit RMS \citep{zhang2019root} (omitted above for clarity). The weights of the memory and the updates $\Delta w_i$ are unnormalized, and the updates are scaled by $1/\sqrt{d}$. We normalize and rescale weight embeddings and memory tokens to match the RMS norm of the language model's token embeddings \citep{li2026unseen}. 

We initialize an empty memory with a fixed, shared $W^M_1 \sim \mathcal{N}(0, 1/d)$ and $W^M_2 = 0$, as in LoRA \citep{hu2021lora}. We initialize output projections of FWP to zero, $W^Q$ and $W^P$ to the identity matrix, and $W^G$ and $b^G$ to zero.

\subsection{Training}
\label{sec:training}

We train FWEM in three stages of increasing difficulty, summarized in Table~\ref{tab:stages}. The first two establish basic memory writing and reading capability with the language model frozen. We adapt it with LoRA in Stage 3, which limits impact on existing capabilities. We optimize FWEM weight matrices with Muon \citep{jordan2024muon} and remaining parameters with AdamW \citep{loshchilov2019adamw}.

\paragraph{Stage 1: Reconstruction.} The first stage trains FWEM to store and reconstruct a single passage. A passage of $T$ tokens $(c_1, \dots, c_T)$ is split into $K$ chunks, written sequentially into an empty memory (Section~\ref{sec:write_to_mem}), then removed from the native context window. During reconstruction, reads follow a fixed schedule with the gate blocked, since untrained memory initially outputs noise, causing a learned gate to close before memory becomes useful (see \emph{Gate Training}). Each turn begins with $M = \lfloor T/4 \rfloor$ memory tokens followed by reads sampled at random positions. The loss is cross-entropy over the passage tokens,
\begin{equation}
    \mathcal{L}_{\mathrm{CE}} = -\frac{1}{T}\sum_{i=1}^T \log p_\theta (c_i \mid c_{<i};\, W^M),
\end{equation}
where $W^M$ is the memory after the $K$ writes and $\theta$ denotes the trainable parameters. We grow passage lengths to 128--256 tokens over the stage.

\paragraph{Stage 2: Continuation.}
In Stage 2, we train with writes that contain text from many passages, training the memory to retain multiple items agnostic to future queries. After memory writes, the model is prompted to continue a target passage $(c_1, \dots, c_T)$ from its first $k \in [8, 16]$ tokens. The prefix cue $(c_1, \dots, c_k)$ is placed at the start of the assistant turn and excluded from the loss, followed by the same fixed read schedule and cross-entropy loss as Stage 1. We scale chunks up to 4,096 tokens and memories up to $N = 12$ writes (roughly 50K tokens).

\input{tables/qualitative-main}

\paragraph{Stage 3: QA Distillation.}
The final stage trains FWEM to answer questions from memory. We construct synthetic QA data and fine-tune the language model with LoRA adapters \citep{hu2021lora} on the attention and recurrence projections only, leaving all MLP layers frozen to discourage memorization \citep{geva2021transformer, meng2022locating}. We also unlock the gate and permit it to place memory tokens.

At fine-tuning time, we first write multiple chunks into $W^M$. For each question-answer pair $(q, a)$ about a source chunk $x$, we distill against a frozen oracle $p_0$ with $x$ entirely in its context window using token-averaged forward KL divergence loss \citep{hinton2015distilling, kim2016sequence},
\begin{equation}
    \mathcal{L}_{\mathrm{KD}} = D_{\mathrm{KL}}\big(p_0(a \mid x, q) \,\|\, p_\theta(a \mid q;\, W^M)\big),
\end{equation}
where $\theta$ includes LoRA. As a further regularizer, we add weighted forward KL terms to $\mathcal{L}_{\mathrm{KD}}$ pulling both no-memory predictions $p_\theta(a \mid q)$ and mismatched-memory predictions $p_\theta(a \mid q;\, \tilde{W}^M)$ toward $p_0(a \mid q)$, where $\tilde{W}^M$ is drawn from unrelated text. We scale writes up to 256 chunks (roughly 1M tokens), sometimes keeping recent chunks in context.

\paragraph{Gate Training.}
Gate training is challenging as it is a discrete decision and as untrained memory tokens have little utility. In Stages 1 and 3 (no updates in Stage 2 for efficiency), we train the gate as a binary classifier to predict whether reading from memory reduces loss \citep{he-etal-2021-efficient, asai2024selfrag}. For each sampled position $t$, let $\ell_t(r)$ be the summed loss over the next tokens after $r$ additional reads. Over a set of lookahead counts $R$, label $y_t$ as whether the best loss reduction per read exceeds a small cost $c$ \citep{graves2016adaptive},
\begin{equation}
    y_t = \bm{1}\!\left[\max_{r \in R} \frac{\ell_t(0) - \ell_t(r)}{r} > c\right].
\end{equation}
We use $R = \{1\}$ with cross-entropy in Stage 1 and fixed-read Stage 3, and $R = \{1, 4, 8\}$ with forward KL to $p_0$ in gated Stage 3. We train $W^G$ and $b^G$ to minimize binary cross-entropy against $y_t$.

\subsection{Inference}
\label{sec:inference}

At inference, FWEM pairs the memory network with a bounded recent context window of at most $W$ tokens ($W = 8{,}192$ in our experiments, excluding the system prompt and query). Once the context exceeds $W$, tokens before the most recent $W$ are sequentially written into memory in $L = 4{,}096$-token chunks (Section~\ref{sec:write_to_mem}) and subsequently evicted from the context window. The language model prefills the system prompt and remaining recent window. The gate retrieves memory tokens during generation (Section~\ref{sec:read_from_mem}). As with reasoning tokens, memory tokens are kept only for the turn that produced them and are not written into memory.

%% file: tables/stages-table.tex
\begin{table*}[t]
\centering
\begin{stagebox}
\renewcommand{\arraystretch}{1.40}
\setlength{\stagecolw}{80pt}
\settowidth{\rolewidth}{\role{Assistant}}
\begin{tabular}{@{}>{\raggedright\arraybackslash}p{\stagecolw}@{\hspace{9pt}}
                >{\raggedright\arraybackslash}p{\rolewidth}@{\hspace{7pt}}
                >{\raggedright\arraybackslash}p{\dimexpr\linewidth-\stagecolw-\rolewidth-16pt\relax}@{}}
\stagehdr{Stage} & \multicolumn{2}{@{}l@{}}{\stagehdr{Training setup}} \\
\stagehdrruleline
\stagecell{1}{Reconstruction}  & \memrole{Memory}  & \inmemory{Write a single passage $c_1 \dots c_T$ to an empty memory in $K$ chunks} \\
                                     & \role{User}       & Reconstruct the passage from memory. \\
                                     & \role{Assistant}  & $\memtok{m_1 \dots m_M}\hspace{0.2em}\inloss{c_1 \dots c_j}\hspace{0.2em}\memtok{m_{M+1}}\hspace{0.2em}\inloss{c_{j+1} \dots c_T}$ \\
\stageruleline
\stagecell{2}{Continuation}    & \memrole{Memory}  & \inmemory{Write many passages (from one or more texts) to one memory in $N$ chunks} \\
                                     & \role{User}       & Continue the passage from memory. \\
                                     & \role{Assistant}  & $c_1 \dots c_k\hspace{0.28em}\memtok{m_1 \dots m_M}\hspace{0.2em}\inloss{c_{k+1} \dots c_j}\hspace{0.2em}\memtok{m_{M+1}}\hspace{0.2em}\inloss{c_{j+1} \dots c_T}$ \\
\stageruleline
\stagecell{3}{QA Distillation} & \memrole{Memory}  & \inmemory{Write a long text to one memory in chunks} \\
                                     & \role{User}       & What stuffed animals live on the seventh floor? \\
                                     & \role{Assistant}  & $\memtok{m_1\,m_2\,m_3}\hspace{0.2em}$\inloss{Three panda bears and}$\hspace{0.2em}\memtok{m_4\,m_5}\hspace{0.2em}$\inloss{one duck live on the seventh floor!} \\
\stagebotruleline
\end{tabular}
\end{stagebox}
\caption{\textbf{Training stages.} The text in the memory row is written to the memory before the turn and is not in the context. Reads generate \memtok{memory tokens}, and only \inloss{text tokens} contribute to the loss. In stages~1 and~2, only the projections and heads are trained (the language model is frozen) and the reads follow a fixed schedule. In stage~3, the gate places the reads and we LoRA the language model as well.}
\vspace{-16pt}
\label{tab:stages}
\end{table*}

%% file: tables/qualitative-main.tex
\begin{table}[t!]
\centering
\begingroup
\definecolor{qtpink}{HTML}{FFCFCF}
\DeclareRobustCommand{\qtchip}[1]{\tcbox[on line, colback=qtpink, colframe=qtpink, boxrule=0pt,
  arc=2.2pt, boxsep=0pt, left=2.2pt, right=2.2pt, top=0.5pt, bottom=0.5pt]{%
  \rule[-0.36ex]{0pt}{1.75ex}\fontsize{7}{8.5}\selectfont\gsans\sansmath\textcolor{black}{$#1$}}}
\newcommand{\qthdr}[2]{%
  \noindent\underline{\textbf{\textsc{#1}}}~{\scriptsize(#2)}\par\vspace{1.2pt}}
\setlength{\aboverulesep}{2.5pt}
\setlength{\belowrulesep}{2.5pt}
\setlength{\abovecaptionskip}{5pt}
\footnotesize
\linespread{1.08}\selectfont
\begin{tabular*}{\columnwidth}{@{}>{\raggedright\arraybackslash}p{\columnwidth}@{}}
\toprule
\qthdr{LongMemEval-M}{1.19M tokens, 289 writes}
\textbf{Q:} How much weight have I lost since I started going to the gym consistently?\par\vspace{1pt}
\textbf{A:} \qtchip{m_1\dots m_7}\;I have lost \qtchip{m_8\dots m_{10}}\;10 pounds since I started going to the gym consistently.\par\vspace{1pt}
\textbf{Ground truth:} 10 pounds \\
\midrule
\qthdr{LongMemEval-S}{117K tokens, 27 writes}
\textbf{Q:} What was the airline that I flied with on Valentine's day?\par\vspace{1pt}
\textbf{A:} \qtchip{m_1\dots m_5}\;I flew \qtchip{m_6\dots m_{45}}\;with \qtchip{m_{46}\dots m_{47}}\;American Airlines on Valentine's Day.\par\vspace{1pt}
\textbf{Ground truth:} American Airlines \\
\midrule
\qthdr{QuALITY}{6.3K tokens, 100\% evicted}
\textbf{Q:} What technology have the people of Venus not developed?\par\vspace{1pt}
\begin{tabular}{@{}lll@{}}
Options: & (A) Electricity & (B) Glassmaking \\
         & (C) Creating fire & (D) Metallurgy
\end{tabular}\par\vspace{1pt}
\textbf{A:} \qtchip{m_1\dots m_3}\;The people of \qtchip{m_4\dots m_6}\;Venus have not developed electricity. A\par\vspace{1pt}
\textbf{Ground truth:} (A) Electricity \\
\midrule
\qthdr{BABILong QA1}{8K vs.\ 512K split}
\textbf{Q:} Where is John?\par\vspace{1pt}
\textbf{A (8K, in window):} The most recent location of John is office.\par\vspace{1pt}
\textbf{A (512K, evicted):} \qtchip{m_1\dots m_4}\;The most recent location of John \qtchip{m_5\dots m_6}\;is \qtchip{m_7\dots m_{10}}\;the office.\par\vspace{1pt}
\textbf{Ground truth:} office \\
\bottomrule
\end{tabular*}
\caption{\textbf{FWEM exemplars on four benchmarks.} Memory tokens are highlighted
(\protect\qtchip{m_1\dots m_k}). The gate reads for evicted facts and skips reads in the 8K window. See Appendix~\ref{app:er} for more.}
\label{tab:qualitative_main}
\vspace{-16pt}
\endgroup
\end{table}

%% file: sections/results.tex
Now we investigate FWEM's performance on long-context streaming and evicted-document benchmarks (Section~\ref{sec:main_results}) and systems efficiency (Section~\ref{sec:efficiency}). We also report ablations (Section~\ref{sec:ablations}) and interpret the gate (Section~\ref{sec:interp}).

\input{tables/main-results}

\input{tables/published-doc}

\subsection{Experimental Setup}
\label{sec:exp_setup}

\paragraph{Model and Training.} We attach FWEM to Qwen3.5-4B \citep{yang2025qwen3}, a hybrid language model with 24 Gated DeltaNet (GDN) \citep{yang2025gateddelta} layers, 8 GQA layers, and a 262K native context window, run in non-thinking mode in training and evaluation. Each stream uses a 52.4M-parameter fast weight MLP (200 MiB in fp32). We train 290M writer, reader, and gate parameters along with 14.4M Stage 3 LoRA parameters for 32K steps (batch size 16) on NVIDIA B200 GPUs, totaling roughly 521 GPU-hours.

For training data, we construct long-context streams (roughly 125M training tokens) across PG-19 books (25\%)~\citep{rae2020compressive} and coding-agent trajectories (75\%)~\citep{yang2024sweagent, wang2025openhands, badertdinov2025swerebench, yang2025swesmith}. Stages 1 and 2 sample passages and chunks directly from these streams. For Stage 3, we prompt Nemotron-3.5-Super-VL-120B \citep{nvidia2026nemotron35} to write questions over chunks of 1K to 4K tokens. We generate on-policy answers using a frozen Qwen3.5-4B (up to 64 tokens) and retain only questions that the model answers correctly with the full chunk in context, but fails to answer without it. Across all three stages, FWEM writes roughly 4B tokens into memory and trains on roughly 110M target tokens. More training details are in Appendix~\ref{app:training}.

\paragraph{Baselines.}

We compare against (i) Qwen3.5-4B controls, including no document, YaRN-extended full context \citep{peng2024yarn}, an 8K recent window without memory, iterative summarization over 4K chunks, and a StreamingLLM-style setup \citep{xiao2024streamingllm} using an 8K sliding KV window with sinks in the attention layers and continuous GDN recurrent states; and (ii) other 4B neural-memory and context-compression baselines, namely $\delta$-mem \citep{lei2026deltamem}, Doc-to-LoRA \citep{charakorn2026doc}, LCLM \citep{li2026end}, Attention Matching \citep{zweiger2026fastkv}, and Cartridges \citep{eyuboglu2026cartridges}. We build on Qwen3.5-4B, an agentic hybrid backbone, to isolate the gains of FWEM on top of native linear attention. We also evaluate public 4B baselines using Qwen3-4B-Instruct-2507 in our harness with a full-context control.
Reproduction details and more comparisons appear in Appendices~\ref{app:faq}, \ref{app:aed}, and~\ref{app:er}.

\input{figures/efficiency}

\input{figures/interp_gate}

\paragraph{Evaluation Protocol.}
We evaluate two regimes spanning 5K to 1.5M tokens. In the streaming regime, FWEM writes older 4K chunks to memory, prefills the trailing 8K tokens and resets GDN state. We use BABILong \citep{kuratov2024babilong} up to 512K, RULER multi-key retrieval \citep{hsieh2024ruler} at 512K, LongMemEval-S/M \citep{wu2025longmemeval} at 115K and 1.5M, and NarrativeQA \citep{kocisky2018narrativeqa} from LongBench \citep{bai2024longbench} at 25K. In the evicted-document regime, FWEM writes the full document in 4K chunks and drops it from context, following \citet{zweiger2026fastkv}. We test QuALITY \citep{pang2022quality} at 6K, QASPER \citep{dasigi2021qasper} at 5K, and LongHealth \citep{adams2025longhealth} at 60K. All methods use identical prompts, greedy decoding, and standard metrics, with Nemotron-3.5-Super-VL-120B judging LongMemEval offline. Unless noted, $\tau = 0$ (more details in Appendix~\ref{app:aed}).

\subsection{Main Results}
\label{sec:main_results}

Table~\ref{tab:qualitative_main} and Figure~\ref{fig:qualitative} show verbatim FWEM outputs across four benchmarks, demonstrating episodic recall of evicted context far beyond its 8K context window. Across LongMemEval-S, 1.19M-token LongMemEval-M, and fully evicted QuALITY, the gate inserts memory tokens right before missing facts and resumes generation. On BABILong QA1, the gate only reads when the answer sits outside the 8K window. More exemplars and failure cases are in Appendix~\ref{app:er}.

Table~\ref{tab:main} reports streaming results from 25K to 1.5M tokens. On Qwen3.5-4B, FWEM leads all $\mathcal{O}(1)$ baselines on four of six benchmarks at constant memory, with larger gains beyond the 262K native window. On 512K BABILong QA1, it matches YaRN full-context with under half the GPU memory and achieves 4.7$\times$ the accuracy of fixed-window controls. On 1.5M-token LongMemEval-M, it is the only same-backbone $\mathcal{O}(1)$ method above no-document. Among Qwen3-4B baselines, $\mathcal{O}(N)$ KV compressors retain strong recall within 262K, but break down at longer horizons as AM-fast hits its 262K cap and LCLM collapses past its latent training length. Doc-to-LoRA similarly degrades across all long tasks as accumulated chunk LoRAs corrupt internal MLP weights. FWEM outperforms or matches $\delta$-mem on every Table~\ref{tab:main} task. However, FWEM shares the same sliding-window floor as StreamingLLM and $\delta$-mem on 512K RULER, reflecting the limit of neural compression on exact lookup of random strings \citep{tandon2025ttte2e} (Appendix~\ref{app:er}).

Table~\ref{tab:published_doc} isolates evicted-document recall with zero context tokens. On short documents (QuALITY and QASPER), $\mathcal{O}(N)$ compressors outperform $\mathcal{O}(1)$ memories. Offline methods trade compute for higher accuracy. FWEM sits near its no-document floor here, as single-pass $\mathcal{O}(1)$ compression retains less fine-grained detail than $\mathcal{O}(N)$ caches (Appendix~\ref{app:ai}). At 60K tokens on LongHealth, FWEM is the only $\mathcal{O}(1)$ method to beat its no-document baseline, outperforming $\delta$-mem and avoiding Doc-to-LoRA's collapse despite nearly equal full-context ceilings.

\input{tables/ablations}
\input{tables/retention}

\subsection{Systems Efficiency}
\label{sec:efficiency}

Figure~\ref{fig:efficiency} profiles peak GPU memory, prefill and write time, and decode latency from 8K to 1M tokens on one B200 (batch size 1, 64-token decode), with 512K metrics across baselines in Table~\ref{tab:main}. FWEM peak memory is 12.4 GB from 16K to 1M tokens, 3.5$\times$ below YaRN full context at 1M. Prefill and write time scale linearly, running 2.8$\times$ faster than full attention at 1M. Chunk writing dominates ingestion time because each 4K chunk appends 10,240 weight embeddings. Decode latency is approximately constant across context lengths, with variations due to the number of memory reads. 


\subsection{Ablations}
\label{sec:ablations}

Table~\ref{tab:ablations} varies the read policy. Disabling reads drops 512K BABILong QA1 by 12.0 points and evicted LongHealth by 4.4 points, confirming that memory reads are beneficial. Static read policies also underperform the learned gate. A 16-read start block in LongHealth is worse than no reads and every-token reads hurt 512K BABILong. Shifting the gate threshold either cuts reads at the cost of evicted recall on BABILong and LongHealth ($\tau = +0.5$) or inflates reads without gains ($\tau = -0.5$) (Appendix~\ref{app:ai}). Finally, Table~\ref{tab:retention} shows that with empty memory, FWEM preserves base Qwen3.5-4B accuracy on MMLU \citep{hendrycks2021mmlu}, GSM8K \citep{cobbe2021gsm8k}, and IFEval \citep{zhou2023ifeval}.

\subsection{Interpretability}
\label{sec:interp}

We interpret memory access in FWEM through its read gate (Figure~\ref{fig:gate_calibration}). On a 512K BABILong example, read probability rises at answer onset, stays low on predictable phrasing, spikes before evicted facts, and drops on punctuation. The read rate tracks next-token entropy, rising $17\times$ from confident to uncertain tokens. In a 512K sweep with 126 writes, the opening read probability acts as a binary eviction switch across the 8K boundary, confirming the gate detects missing context rather than relying on length shortcuts. Appendix~\ref{app:ai} provides additional mechanistic analysis.

%% file: tables/main-results.tex
\begin{table*}[t]
\centering
\scriptsize
\renewcommand{\arraystretch}{1.05}
\setlength{\tabcolsep}{0pt}
\begin{tabular*}{\textwidth}{@{\extracolsep{\fill}}lcccccccccc@{}}
\toprule
& & \multicolumn{3}{c}{Beyond 262K} & \multicolumn{3}{c}{8K to 262K} & \multicolumn{3}{c}{Cost at 512K} \\
\cmidrule(lr){3-5} \cmidrule(lr){6-8} \cmidrule(lr){9-11}
& & BBL\,QA1\,$\uparrow$ & LME-M\,$\uparrow$ & RULER\,$\uparrow$
  & BBL\,QA1\,$\uparrow$ & LME-S\,$\uparrow$ & NarrQA\,$\uparrow$
  & Memory\,$\downarrow$ & Prefill\,$\downarrow$ & Decode\,$\downarrow$ \\
Method & State
  & (512K) & (1.5M) & (512K)
  & (128K) & (115K) & (25K)
  & (GB) & (s) & (ms) \\
\midrule
\multicolumn{11}{@{}l}{\textit{Qwen3.5-4B}} \\
No document & --
  & 0.0 & 8.2 & 0.0
  & 0.0 & 8.0 & 7.8
  & 8.6 & 0.1 & 30.5 \\
Full context (YaRN)\textsuperscript{1} & $\mathcal{O}(N)$
  & 14.0 & 32.8 & 73.7
  & 54.0 & 66.6 & 30.2
  & 28.0 & 54.6 & 29.8 \\
\midrule
Recent window (8K) & $\mathcal{O}(1)$
  & 3.0 & 6.8 & 1.7
  & 15.0 & 12.4 & 21.0
  & 11.1 & 0.2 & 30.5 \\
StreamingLLM (8K+GDN) & $\mathcal{O}(1)$
  & 3.0 & 6.0 & 1.7
  & 17.0 & 12.0 & 18.0
  & 11.2 & 10.9 & 33.5 \\
Iterative summary & $\mathcal{O}(1)$
  & 3.0 & 6.8 & \textbf{2.3}
  & 16.0 & 15.0 & \textbf{23.4}
  & 11.1 & --\textsuperscript{2} & 30.8 \\
FWEM (8K, ours) & $\mathcal{O}(1)$
  & \textbf{14.0} & \textbf{11.0} & 1.7
  & \textbf{24.0} & \textbf{17.0} & 21.5
  & 12.4 & 30.0 & 37.0 \\
\midrule[0.75pt]
\multicolumn{11}{@{}l}{\textit{Qwen3-4B-Instruct-2507}} \\
Full context (262K) & $\mathcal{O}(N)$
  & 8.0\textsuperscript{3} & 9.4\textsuperscript{3} & 27.7\textsuperscript{3}
  & 46.0 & 43.0 & 27.6
  & 51.5\textsuperscript{3} & 66.3\textsuperscript{3} & 26.5\textsuperscript{3} \\
\midrule
$\delta$-mem\textsuperscript{4} & $\mathcal{O}(1)$
  & 3.0 & 10.6 & 1.7
  & 18.0 & 16.8 & 11.1
  & 10.0 & 14.2 & 36.7 \\
Doc-to-LoRA\textsuperscript{4} & $\mathcal{O}(1)$
  & 0.0 & 0.2 & 0.0
  & 0.0 & 0.0 & 5.5
  & 37.0\textsuperscript{5} & 15.1 & 25.6 \\
LCLM 16$\times$ & $\mathcal{O}(N)$
  & 0.0 & 0.0 & 0.7
  & 6.0 & 37.4 & 23.7
  & 19.4 & 4.7 & 16.8 \\
AM-fast (50$\times$) & $\mathcal{O}(N)$
  & --\textsuperscript{3} & --\textsuperscript{3} & --\textsuperscript{3}
  & 25.0 & 18.2 & 16.2
  & 58.8\textsuperscript{3} & 367.6\textsuperscript{3} & 47.7\textsuperscript{3} \\
\bottomrule
\end{tabular*}
\caption{\textbf{Controlled long-context evaluation.} Greedy decoding; BBL is BABILong QA1 (QA1--5 in App.~\ref{app:er}); cost on one B200. Bold: best Qwen3.5-4B $\mathcal{O}(1)$ (FWEM leads 4/6).
\textsuperscript{1}YaRN 4$\times$ caps at 1.01M. \textsuperscript{2}Excludes summary time.
\textsuperscript{3}Last 262K (no YaRN); cost at 256K.
\textsuperscript{4}No window on NarrQA ($\delta$-mem) or any task (D2L).
\textsuperscript{5}Unmerged chunk LoRAs ($\mathcal{O}(N)$ VRAM).}
\label{tab:main}
\vspace{-16pt}
\end{table*}

%% file: tables/published-doc.tex
\begin{table}[t]
\centering
\scriptsize
\renewcommand{\arraystretch}{1.05}
\setlength{\tabcolsep}{0pt}
\begin{tabular*}{\columnwidth}{@{\extracolsep{\fill}}lccccc@{}}
\toprule
& & Write\,$\downarrow$ & QuALITY\,$\uparrow$ & QASPER\,$\uparrow$ & LHealth\,$\uparrow$ \\
Method & State & (s) & (6K) & (5K) & (60K) \\
\midrule
\multicolumn{6}{@{}l}{\textit{Qwen3-4B (\citealp{zweiger2026fastkv}; Instruct-2507 on LHealth)}} \\
Full / No doc & -- & -- & 71.1/36.8 & 44.4/10.4 & 80.3/34.2 \\
\midrule
AM (self-study) & $\mathcal{O}(N)$ & 47.3\textsuperscript{1} & 65.0 & 37.3 & 64.5 \\
Cartridges & $\mathcal{O}(N)$ & 17.4K\textsuperscript{1} & 59.9 & -- & 64.8 \\
\midrule[0.75pt]
\multicolumn{6}{@{}l}{\textit{Qwen3-4B-Instruct-2507 (our harness)}} \\
Full / No doc & -- & -- & 72.4/38.8 & 40.4/13.3 & 79.2/36.8 \\
\midrule
LCLM 16$\times$ & $\mathcal{O}(N)$ & 0.1 & 59.4 & 33.3 & 61.5 \\
AM-fast & $\mathcal{O}(N)$ & 4.6 & 57.6 & 22.9 & 51.5 \\
\midrule[0.3pt]
$\delta$-mem & $\mathcal{O}(1)$ & 0.2 & 28.9 & 16.3 & 32.5 \\
Doc-to-LoRA & $\mathcal{O}(1)$ & 0.4 & 40.9 & 18.7 & 0.8 \\
\midrule[0.75pt]
\multicolumn{6}{@{}l}{\textit{Qwen3.5-4B (our harness)}} \\
Full / No doc & -- & -- & 72.9/40.9 & 46.6/12.8 & 78.8/39.0 \\
\midrule
FWEM (ours) & $\mathcal{O}(1)$ & 0.5 & 39.9 & 13.4 & 45.2 \\
\bottomrule
\end{tabular*}
\caption{\textbf{Evicted-document memory and write time.} Documents are fully evicted from context. 6K write time on one B200. AM and Cartridges use
50$\times$ compression. FWEM is
the only $\mathcal{O}(1)$ method beating its no-doc at 60K. \textsuperscript{1}One
H100.}
\label{tab:published_doc}
\vspace{-16pt}
\end{table}

%% file: figures/efficiency.tex
\begin{figure}[t]
\centering
\includegraphics[width=\columnwidth]{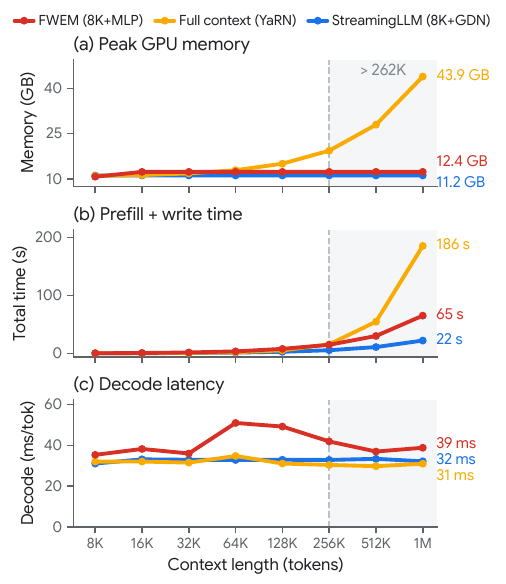}
\caption{\textbf{Peak GPU memory, prefill time, and decode latency from 8K to 1M tokens.} On one B200 with Qwen3.5-4B. FWEM keeps peak memory flat at 12.4 GB and scales prefill time linearly (65 s vs. 186 s for YaRN full context at 1M tokens).
}
\label{fig:efficiency}
\end{figure}

%% file: figures/interp_gate.tex
\begin{figure}[t]
\centering
\includegraphics[width=\columnwidth]{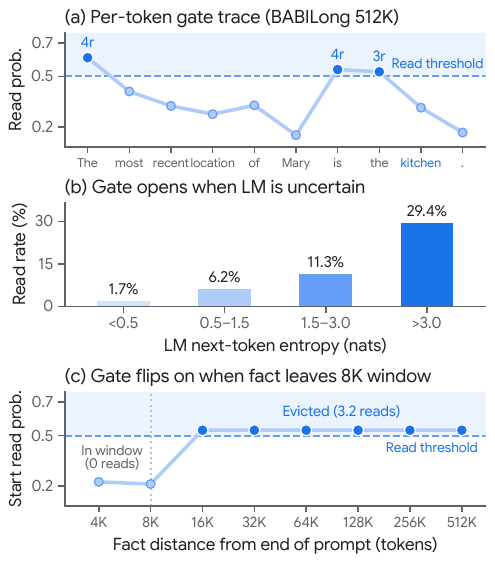}
\caption{\textbf{Mechanistic behavior of the learned gate.} (a)~Per-token read probability on a 512K BABILong example; (b)~read rate vs language-model next-token entropy; (c)~opening read probability vs fact distance (fixed 512K). The gate is closed on syntax and in-window facts, and opens when needed facts are uncertain.}
\label{fig:gate_calibration}
\vspace{-8pt}
\end{figure}

%% file: tables/ablations.tex
\begin{table}[t]
\centering
\scriptsize
\renewcommand{\arraystretch}{1.05}
\setlength{\tabcolsep}{0pt}
\begin{tabular*}{\columnwidth}{@{\extracolsep{\fill}}lcccc@{}}
\toprule
Policy & BBL 512K\,$\uparrow$ & BBL reads & LHealth\,$\uparrow$ & NarrQA\,$\uparrow$ \\
\midrule
No reads & 2.0 & 0.0 & 40.8 & 20.6 \\
Fixed start (16) & 13.0 & 16.0 & 34.0 & 19.9 \\
Every token & 8.0 & 11.0 & \textbf{46.0} & 19.9 \\
\midrule
Gate ($\tau = +0.5$) & 13.0 & 3.1 & 43.0 & 20.6 \\
Gate ($\tau = 0.0$, ours) & \textbf{14.0} & 10.6 & 45.2 & \textbf{21.5} \\
Gate ($\tau = -0.5$) & 11.0 & 41.9 & 45.0 & 20.5 \\
\bottomrule
\end{tabular*}
\caption{\textbf{Read-policy ablation.} Fixed weights across read schedules and gate thresholds $\tau$. The trained gate ($\tau = 0$) gives the best overall balance.}
\label{tab:ablations}
\vspace{-16pt}
\end{table}

%% file: tables/retention.tex
\begin{table}[t]
\centering
\scriptsize
\renewcommand{\arraystretch}{1.05}
\setlength{\tabcolsep}{0pt}
\begin{tabular*}{\columnwidth}{@{\extracolsep{\fill}}lccc@{}}
\toprule
Model & MMLU\,$\uparrow$ & GSM8K\,$\uparrow$ & IFEval\,$\uparrow$ \\
\midrule
Qwen3.5-4B & 71.7 & 87.3 & \textbf{80.6} \\
FWEM (empty memory) & \textbf{72.0} & \textbf{88.3} & 79.7 \\
\bottomrule
\end{tabular*}
\caption{\textbf{Base-model capability retention.} Short-context accuracy with an empty memory under
greedy decoding. Training FWEM does not degrade base-model capabilities.}
\label{tab:retention}
\vspace{-16pt}
\end{table}

%% file: sections/related_work.tex
\paragraph{Context Management.} Prior work extends the reach of a language model's fixed context window by evicting old tokens \citep{xiao2024streamingllm}, compressing context into latent tokens or compacted KV caches \citep{ge2024icae, eyuboglu2026cartridges, li2026end, zweiger2026fastkv}, or offloading history to external text stores for retrieval, iterative summarization, and recursive calls \citep{packer2023memgpt, chhikara2025mem0, li2026selfcompact, zhang2026recursive, shao2026context}. These methods either discard context or store it as text, soft tokens, or cached activations while the model weights remain static.

\paragraph{Efficient Attention.} Alternatives to standard attention \citep{vaswani2017attention}, including sparse attention \citep{yuan2025nsa}, state-space models \citep{gu2024mamba, dao2024mamba2}, and linear attention with its delta-rule variants \citep{schlag2021fastweights, yang2024deltanet, yang2025gateddelta, kimiteam2025kimilinear}, handle long context more efficiently, at subquadratic cost. Linear attention in particular can be thought of as a form of fast weight programming \citep{schlag2021fastweights}. These methods redesign the sequence model backbone rather than extend existing pretrained models.

\paragraph{Test-Time Training.} Test-time training treats model parameters as a state updated by self-supervised gradient steps as tokens arrive \citep{sun2020test, sun2025ttt, tandon2025ttte2e}. FWEM shares the goal of adapting weights at inference but takes no gradient step.

\paragraph{Neural Memory Modules.} Closest to our work are neural memories that store context in the weights of an auxiliary network \citep{behrouz2025titans}, including modules attached to pretrained Transformers \citep{cho2026mone, pan2026titanllama}. These methods rely on gradient-based updates at inference. Recent gradient-free alternatives apply a fixed delta rule to small per-layer states \citep{lei2026deltamem} or use a hypernetwork to inject LoRA adapters directly into the language model \citep{charakorn2026doc}. FWEM instead updates a separate MLP store with a learned fast weight programmer head, and fuses memory at the token level.

%% file: sections/discussion.tex
We frame memory as a new input modality by giving language models external neural fast weight memory. Akin to vision-language models, FWEM brings information from persistent external weights into the token stream, letting the LLM neurally manage its own history without a growing KV cache. Keeping context in compact fixed-size fast weights makes long-horizon local inference more practical and could enable more expressive agent swarms.

\paragraph{Neuroscience Connection.} FWEM closely echoes the division of cognition and memory in the brain. Complementary Learning Systems (CLS) theory separates slow neocortical learning of general knowledge from fast hippocampal storage of episodic experience \citep{mcclelland1995there}. Under uncertainty, humans shift from context-based inference to episodic recall \citep{nicholas2022uncertainty, nicholas2026episodic}, similar to FWEM's uncertainty-sensitive read gate (Section~\ref{sec:interp}). Hippocampal-neocortical communication also relies on asymmetric direct and indirect pathways in which the prefrontal cortex directs memory organization and retrieval while the hippocampus directly projects onto the prefrontal cortex \citep{eichenbaum2017prefrontal, yadav2022prefrontal, desousa2026prefrontal}. FWEM parallels this loop by keeping general reasoning in a stable backbone that orchestrates writes and autoregressive reads over an external memory.

\paragraph{Limitations.} Currently, FWEM has several limitations. First, although the supervised linear gate is simple and interpretable, training it with fixed-cost lookahead labels is brittle and has failure modes. Second, a single dense MLP with additive updates suffers from interference across hundreds of writes (Appendix~\ref{app:ai}), limiting verbatim lookup and capacity. Third, FWEM is trained at modest scale. Finally, writes have prefill overhead from numerous weight embeddings when not amortized over long streams.

\paragraph{Future Work.}
There are many ways to scale and improve FWEM. Among them, read control should move beyond supervised gate labels to reinforcement learning. In particular, the gate likely can be replaced by a post-trained \texttt{<memory>} token, allowing interleaved memory reads within reasoning \citep{wei2022chainofthought}. For memory, sparse stores, deeper architectures, learned forgetting, and dynamic write triggers could curb interference and cut write overhead. For practical deployment, we prioritize integrating FWEM with inference engines and making memory hot-swappable. Memory reads also offer a lightweight interpretability tool for studying LLM confidence and hallucination. Finally, FWEM can be integrated with other modalities, such as vision, to support long-context visual computer use and robotics.

%% file: sections/conclusion.tex
We introduce FWEM as a novel architecture for external neural memory. We show that language models can write to and read from their own fast weight memories with light adaptation, offering a scalable foundation for continual learning and efficient long-horizon inference.

%% file: sections/acknowledgements.tex
We acknowledge the MIT Office of Research Computing and Data and the Massachusetts Green High Performance Computing Center (MGHPCC) for providing high performance computing resources that have contributed to the research results reported within this paper. We thank Cameron Netland for helpful feedback on the prose.

%% file: sections/ai_acknowledge.tex
The authors used generative AI tools for several tasks during this project, including literature exploration, constructing substantial portions of the codebase, generating synthetic data used in the research, automated evaluation and trace diagnosis, refining the model architecture and experiments, assisting with the interpretation of select results, preparing tables and figures, and improving the clarity of portions of the manuscript. All core architectural ideas and research setup were conceived by the authors without AI tools. The authors reviewed and validated generated outputs and take full responsibility for the content of the paper. This disclosure statement is intended to provide transparency and does not replace the methodological description in the main paper required to understand and reproduce the work.

%% file: sections/impact_statement.tex



This paper presents work whose goal is to advance the field of Machine Learning. There are many potential societal consequences of our work, none of which we feel must be specifically highlighted here.

%% file: sections/appendix/faq.tex
\subsection{Why should memory be external and not internal?}

There are two main reasons. 

First, pretraining synthesizes extensive world knowledge into generalizable representations \citep{huh2024platonic, balestriero2026proving} alongside emergent agentic and reasoning capabilities \citep{andreas-2022-language, wei2022chainofthought}. But most information encountered during a language model's lifetime, particularly in agentic settings, is episodic and specific to a user. We therefore argue that acquiring new memories should not overwrite existing general abstractions in language models, and should instead occur in an external module. This is consistent with Complementary Learning Systems (CLS) theory in neuroscience \citep{mcclelland1995there}, which separates fast and slow learning of events into distinct components of the brain. We believe reasoning should occur in relatively stable representations and memory in a more plastic mechanism. An external memory component allows for a superior balance of stability and plasticity than purely unified internal memory.

Second, decoupling memory brings clear empirical and practical benefits. Empirically, keeping updates external preserves base-model performance on MMLU, GSM8K, and IFEval when memory is empty (Table~\ref{tab:retention}) and avoids the long-context generation collapse observed in Doc-to-LoRA when accumulating chunk updates directly into internal MLP weights (Tables~\ref{tab:main} and~\ref{tab:published_doc}). Practically, an external module turns each stream's history into a standalone weight file that can be isolated, swapped, or reset per user without modifying the shared backbone.

\subsection{Why generate memory tokens autoregressively?}

Early on, we experimented with a cross-attention write similar to Perceiver architectures \cite{jaegle2021perceiver} and a read path that emitted a fixed number of tokens into the token stream, inspired by visual language models \cite{liu2023visualinstructiontuning}. With this setup, however, the memory tokens collapsed to document-agnostic soft prompts rather than specializing to specific contexts and carrying crucial information. We speculate that a fixed prefix forces the model to anticipate everything it needs upfront, and cannot adapt its read budget to queries of varying difficulty or fetch additional details mid-answer.

By deciding autoregressively whether to emit a text or memory token, FWEM enables flexible, context-dependent recall. In our ablations (Table~\ref{tab:ablations}), replacing gated reads with a fixed 16-read start block drops evicted-document LongHealth accuracy from 45.2 to 34.0. By contrast, the learned gate adapts mean read counts from 0.0 on in-window 8K inputs to 40.2 on QASPER (Table~\ref{tab:gate_calibration}) and inserts reads right before evicted facts during decoding (Table~\ref{tab:qualitative_main} and Appendix~\ref{app:er}) in an interpretable way.

\subsection{The gate seems to be a weakness, why use supervised training?}

We agree. The primary focus of this paper is to develop and outline a novel architecture for neural memory and continual learning, FWEM. Even with simple supervised lookahead labels (Section~\ref{sec:training}), Figure~\ref{fig:gate_calibration} and Table~\ref{tab:gate_calibration} show that the gate is already responsive to language model uncertainty and context eviction. And Table~\ref{tab:gate_sweep} shows that the trained threshold $\tau = 0$ is good.

At the same time, a fixed per-read cost ($c = 0.05$ nats/read) can be overly conservative on short multiple-choice answers such as QuALITY (Table~\ref{tab:gate_calibration}). We encourage future work to explore creative solutions for arbitration of text and memory tokens including generating memory tokens through the unembedding matrix and reinforcement learning methods.

\subsection{What about the memory MLP, is it optimal?}

A well-explored finding is that MLPs behave similarly to key-value stores \citep{geva2021transformer, meng2022locating, garcia2026mlps}. We are confident in our 10,240-neuron MLP (Tables~\ref{tab:hyperparams_dims}--\ref{tab:hyperparams}) as a clean, interpretable baseline whose emitted memory tokens act as continuous non-lexical latent vectors (Table~\ref{tab:memory_tokens}) and correctly steer behavior.

Owing to limited compute resources (over 500 B200 GPU-hours per run), we are unable to ablate the memory or writer designs (e.g., depth, FWP layers, or fixed-rule updates, though Tables~\ref{tab:main} and~\ref{tab:published_doc} compare against native GDN and $\delta$-mem). Our write-geometry analysis (Figure~\ref{fig:store_geometry}) shows that dense additive updates cause interference at high write counts. Therefore, we believe that future work should explore different memory designs: depths, sparsity, gating, and forgetting, among other ideas.

\subsection{How do we better train FWEM for real-world use?}

As part of an agentic system, an idealized version of FWEM would not reset at all. Our current three-stage schedule scales up to finite 256-write (1M-token) episodes starting from a blank memory (Table~\ref{tab:hyperparams_stages} and Figure~\ref{fig:training_curves}), whereas a real agent should retain information about the user across all conversations and interactions. We expect that continued fine-tuning for integration with agentic and reasoning capabilities is needed to align episodic memory with extended real-world use cases. We anticipate additional research is needed to protect user privacy and security with FWEM, and we see local deployment as a promising avenue for such privacy.

Second, while models change, historical interactions do not. For real-world use, FWEM needs to be hot-swappable between different models and model architectures. We see this as an open research question with implications for latent communication and multi-agent systems.

\subsection{Will FWEM replace agent harnesses?}

No. We envision a memory hierarchy for agents. FWEM provides episodic neural memory for language models. We see harnesses as the agentic analogue of human text-based information storage and communication. 

Similarly, we exclude text-based RAG from Tables~\ref{tab:main} and~\ref{tab:published_doc} because it keeps an $\mathcal{O}(N)$ external text index on disk rather than a fixed-size $\mathcal{O}(1)$ neural state, occupying the complementary archival tier of this hierarchy.

\subsection{How will FWEM be suitable for local use?}

We believe that FWEM will be well suited to local deployments, where the KV cache creates severe memory pressure at long context lengths \citep{hooper2024kvquant}.

In Figures~\ref{fig:efficiency} and~\ref{fig:context_scaling}, FWEM maintains a constant peak GPU memory of 12.4 GB from 16K to 1M tokens, comparable to StreamingLLM \citep{xiao2024streamingllm} and well below YaRN full context (28.0 GB at 512K and 43.9 GB at 1M, which exceeds common local GPU VRAM or unified memory limits). Moreover, as evidenced in Table \ref{tab:main}, FWEM strengthens short-window models by providing neural recall over evicted context without growing the active cache.

\subsection{Why did we choose Qwen3.5-4B instead of Qwen3-4B?}
\label{app:faq-backbone}

There are two main reasons. First, we wanted to evaluate FWEM on a modern hybrid architecture built for strong general and agentic workloads rather than only a pure-attention Transformer. As noted in Section~\ref{sec:exp_setup}, Qwen3.5 combines 24 GDN layers with 8 GQA layers. Qwen3.5 is also superior to its predecessor in tool-use behavior, which aligns with FWEM's design, where the model neurally decides when to query memory much like deciding when to invoke a tool. Future work can ablate whether better memory use ability emerges from stronger tool-use and agentic performance.

Second, a hybrid backbone lets us cleanly isolate the effects of built-in recurrent state across same-backbone baselines. Recent window (8K) prefills only the trailing 8K tokens with neither continuous GDN state nor external memory, whereas StreamingLLM (8K + GDN) maintains continuous recurrent state across all 24 GDN layers over the full stream (Appendix~\ref{app:aed}). FWEM does not carry continuous GDN state from evicted chunks. It prefills only the trailing 8K window and relies strictly on its external fast-weight memory for evicted context. Outperforming StreamingLLM (8K+GDN) on Qwen3.5-4B (Tables~\ref{tab:main} and~\ref{tab:babilong_breakdown}) therefore isolates what external fast-weight memory adds beyond native linear-attention recurrence, which a pure-attention model like Qwen3-4B cannot test.

Since publicly available 4B neural-memory and compression baselines release checkpoints and/or configurations for Qwen3-4B-Instruct-2507, we evaluate them in our harness on their native backbone alongside its own full-context control (Tables~\ref{tab:main}, \ref{tab:published_doc}, and~\ref{tab:repro}). On LongHealth (78.8 vs 79.2) and QuALITY (72.9 vs 72.4), the two backbones have nearly identical full-context ceilings, confirming that FWEM's gains over other $\mathcal{O}(1)$ methods are not simply a backbone advantage.

\subsection{Why are other neural memory methods like Titans, TTT-E2E, MoNe, and Titan-Llama not in the main comparisons?}

Our controlled runs in Tables~\ref{tab:main} and~\ref{tab:published_doc} cover, to our knowledge, every 4B neural-memory and context-compression method with publicly available checkpoints or implementations, allowing all models to be evaluated under shared prompts, greedy decoding, and verified wrappers (Tables~\ref{tab:benchmarks} and~\ref{tab:repro}, Appendix~\ref{app:aed}).

Other prominent neural-memory systems cannot be evaluated head-to-head at 4B under a matched protocol because they differ along multiple axes: backbone scale, scratch pretraining without public QA checkpoints or inference code, test-time gradient updates, or task-specific fine-tuning. Specifically, Titans \citep{behrouz2025titans} trains 170M to 760M models from scratch with per-token test-time gradients and has no public weights. TTT-E2E \citep{tandon2025ttte2e} trains 125M to 3B JAX models from scratch with mini-batch test-time SGD and provides no QA inference code (we compare against its reported 3B RULER S-NIAH scaling in Table~\ref{tab:published_ruler}). MoNe \citep{cho2026mone} targets a 0.5B backbone meta-trained directly on synthetic RULER tasks (1K to 4K) and reports RULER only. Lastly, Titan-Llama \citep{pan2026titanllama} targets a 1B backbone fine-tuned on QuALITY that retains full $\mathcal{O}(N)$ attention in 12 of 16 layers by default. We therefore keep these systems out of the controlled 4B tables and compare published RULER scaling separately in Table~\ref{tab:published_ruler} (Appendix~\ref{app:er}).

Earlier memory-augmented LMs, including episodic and latent-pool memories \citep{das2024larimar,wang2024memoryllm,wu2022memorizing}, recurrent and compressive attention \citep{bulatov2022rmt,rodkin2024armt,munkhdalai2024infini,chevalier2023autocompressors}, and single-pass adapter generators \citep{chen2025generativeadapter}, similarly target smaller or modified backbones or fixed prefixes, whereas FWEM leaves the backbone intact and reads variable-length memory tokens autoregressively.

\subsection{Why does FWEM sit at the sliding-window floor on RULER when it performs well on natural language benchmarks?}

As noted by \citet{tandon2025ttte2e}, synthetic needle-in-a-haystack tasks test lossless hash lookup of high-entropy random digits and 32-character UUIDs, which favors uncompressed KV caches over fixed-size weight compression. We observe human episodic memory tends to retain semantic gist and entities rather than arbitrary random strings. We note every general-purpose $\mathcal{O}(1)$ memory without synthetic RULER meta-training lands on the same sliding-window floor once needles leave the active window.

In Table~\ref{tab:published_ruler}, FWEM matches StreamingLLM, Mamba-2, GDN, and test-time-gradient TTT-E2E from 8K to 128K, and \citet{pan2026titanllama} report the same collapse for all-local $\mathcal{O}(1)$ Titan-Llama.

We verified that the read gate is not bottlenecking RULER performance since the gate detects evicted needles reliably in Figure~\ref{fig:gate_calibration}, and on 524K RULER Multi-Value (Table~\ref{tab:qual_failures}) FWEM triggers 93 memory reads and recovers the narrative gist of the surrounding book, yet cannot copy 7-digit numbers verbatim. This suggests that capacity and interference limit verbatim recall. We leave to future work sparse MLP stores with greater capacity and sparse writes which may enable stronger verbatim recall.

%% file: sections/appendix/training.tex
We enumerate the hyperparameters and present training curves below for reproducibility. Tables~\ref{tab:hyperparams_dims}--\ref{tab:hyperparams_stages} list all architecture dimensions, module shapes, parameter counts, optimizers, and stage schedules. Figure~\ref{fig:training_curves} plots held-out loss across Stages 1--3.

\paragraph{Data and Token Budgets.} We split the corpus into 1,900 training streams and 100 validation streams of 65,536 tokens. Stage 3 filtering retains roughly 46K chunks with valid QA pairs. Each Stage~3 training example writes 4K chunks into memory (depths in Table~\ref{tab:hyperparams_stages}) and trains on up to 4 questions about them, backpropagating only through the queried chunks while other writes run detached. Across all three stages, FWEM writes roughly 4.05B tokens into memory (31M in Stage 1, 326M in Stage 2, and 3.69B in Stage 3) and computes loss over roughly 110M target tokens.

PG-19 streams draw strictly from the train split (25\% of data), whereas RULER uses the test split, BABILong queries synthetic bAbI facts absent from PG-19, and LongMemEval and LongHealth contain no PG-19 text.

\paragraph{Schedules.} Constant-LR phases use a 50-step linear warmup, cosine phases decay to one tenth of peak LR, and global gradient clipping is 1.0. We select the evaluated checkpoint at step 400 of the final 500-step decay by held-out validation loss (32 held-out examples per 100 steps).

\paragraph{Stage 3 Regularizers, Gate Probing, and Stabilizers.}
Stage 3 warms up QA distillation for 6,000 fixed-read steps (2,000 with a frozen LM, then 4,000 with LoRA) while training the gate offline, then switches to autoregressive gated reads for the final 3,000 steps as depth scales up to 256 writes. To prevent memory-agnostic shortcuts (such as soft-prompts on formatting) and preserve base-model calibration on evicted questions, Stage 3 adds the dual prior anchor regularizer from Section~\ref{sec:training} to $\mathcal{L}_{\mathrm{KD}}$,
\begin{equation}
  \mathcal{L}_{\mathrm{anchor}}
  = \lambda_b\, D_{\mathrm{KL}}\!\big(p_0(a \mid q) \,\|\, p_\theta(a \mid q)\big)
  + \lambda_w\, D_{\mathrm{KL}}\!\big(p_0(a \mid q) \,\|\, p_\theta(a \mid q;\, \tilde{W}^M)\big),
  \label{eq:app-anchor}
\end{equation}
with $\lambda_b = \lambda_w = 0.5$ during gated reads ($\lambda_b = 1.0, \lambda_w = 0$ during the 4,000 fixed-read LoRA steps), where $\tilde{W}^M$ is a memory written from unrelated text. During gated Stage 3, we place two gate probes per answer, one at the start and one at a uniformly random subsequent token position. A probe is positive if $r \in R = \{1, 4, 8\}$ extra reads lower summed forward Teacher-KL over the next up to 16 tokens by more than $c = 0.05$ nats per read. Memory reads use 1-step truncated BPTT to stop gradient explosion across consecutive reads. For outlier episodes, we clip per-example gradients at 4$\times$ the exponential moving average of recent norms (decay 0.98) and skip episodes above 12$\times$.

\input{sections/appendix/tables/hyperparams}

\input{sections/appendix/figures/training_curves}

%% file: sections/appendix/tables/hyperparams.tex

\begin{table}[H]
\centering
\footnotesize
\renewcommand{\arraystretch}{1.08}
\setlength{\tabcolsep}{14pt}
\begin{tabular}{@{}llr@{}}
\toprule
Symbol & Definition & Value \\
\midrule
$d$ & Backbone hidden dimension & 2,560 \\
$n$ & Memory hidden width ($4d$) & 10,240 \\
$L_{\mathrm{fwp}}$ & FWP transformer layers & 2 \\
$H$ & FWP attention heads & 20 \\
$d_{\mathrm{head}}$ & FWP attention head width & 128 \\
$d_{\mathrm{ff}}$ & FWP SwiGLU hidden width & 6,912 \\
$W$ & Inference context window & 8,192 \\
$L$ & Write chunk length & 4,096 \\
$r$ & Stage 3 LoRA rank & 16 \\
$\alpha$ & Stage 3 LoRA scale & 32 \\
\bottomrule
\end{tabular}
\caption{\textbf{Dimensions of FWEM components.} Dimensional constants applied at training and
(where applicable) inference on Qwen3.5-4B. Module shapes in Table~\ref{tab:hyperparams} are
expressed in terms of these symbols.}
\label{tab:hyperparams_dims}
\end{table}

\begin{table}[H]
\centering
\footnotesize
\renewcommand{\arraystretch}{1.08}
\setlength{\tabcolsep}{12pt}
\begin{tabular}{@{}llr@{}}
\toprule
Module & Shape & Params \\
\midrule
Weight projection ($\mathrm{WeightProj}$) & $2d \to 2d \to d$ & 39.3M \\
FWP layers ($\times L_{\mathrm{fwp}}$) & $d \to d$ attn, $d \to d_{\mathrm{ff}} \to d$ SwiGLU & 158.6M \\
FWP output projection & $d \to 4d \to 2d$ & 78.7M \\
Memory head ($W^Q, W^P$) & $d \times d$ ($\times 2$) & 13.1M \\
Gate ($W^G, b^G$) & $d \to 1$ & 2.6K \\
Stage 3 LoRA & 152 attention and GDN projections & 14.4M \\
\midrule
Total trainable (Stages 1--2) & FWEM only & 289.7M \\
Total trainable (Stage 3) & FWEM and LoRA & 304.1M \\
Per-stream memory & $W^M_1 \in \mathbb{R}^{n \times d}$, $W^M_2 \in \mathbb{R}^{d \times n}$ & 52.4M \\
\bottomrule
\end{tabular}
\caption{\textbf{Parameter counts of FWEM components.} FWEM adds 289.7M trainable parameters in
Stages 1--2 and 14.4M Stage 3 LoRA parameters on attention and GDN projections while keeping all
backbone MLPs frozen.}
\label{tab:hyperparams}
\end{table}

\begin{table}[H]
\centering
\footnotesize
\renewcommand{\arraystretch}{1.08}
\setlength{\tabcolsep}{12pt}
\begin{tabular}{@{}llcc@{}}
\toprule
Parameter group & Optimizer & Momentum / $\beta$ & Weight decay \\
\midrule
2-D memory matrices & Muon & $\mu = 0.95$ & 0.1 \\
1-D biases and gate & AdamW & $(0.9, 0.999)$ & 0.0 \\
Stage 3 LoRA & AdamW & $(0.9, 0.999)$ & 0.1 \\
\bottomrule
\end{tabular}
\caption{\textbf{Optimizer configuration by parameter group.} Optimizer assignments shared across
all training stages. All 2-D FWEM weight matrices use Muon, while biases, the gate, and Stage 3
LoRA use AdamW.}
\label{tab:hyperparams_opt}
\end{table}

\begin{table}[H]
\centering
\footnotesize
\renewcommand{\arraystretch}{1.08}
\setlength{\tabcolsep}{9pt}
\begin{tabular}{@{}llccccc@{}}
\toprule
Stage & Depth & Memory LR & LoRA LR & Probes & Read cost $c$ & Steps \\
\midrule
Stage 1 (64--128 tok) & 1--2 writes & $3\times 10^{-4}$ & -- & 4 & 0.01 & 11,000 \\
Stage 1 (128--256 tok) & 1--3 writes & $10^{-4}$ & -- & 4 & 0.01 & 4,600 \\
Stage 2 (continuation) & 1--12 writes & $2\times 10^{-4}$ & -- & 0 & -- & 7,400 \\
Stage 3 (fixed, frozen LM) & 1--12 writes & $10^{-4}$ & -- & 4 & 0.01 & 2,000 \\
Stage 3 (fixed, LoRA) & 1--12 writes & $10^{-4}$ & $3 \times 10^{-5}$ & 4 & 0.01 & 4,000 \\
Stage 3 (gated reads) & 1--256 writes & $5\times 10^{-5}$ & $3\times 10^{-5}$ & 2 & 0.05 & 3,000 \\
\bottomrule
\end{tabular}
\caption{\textbf{Training schedule by stage.} Memory write depth, peak learning rates, gate probes
per answer, read cost $c$ in nats, and optimizer steps at global batch size 16. Write depth scales
from single passages to 1M-token streams, and learning rates decay to one tenth of peak in the final
cosine phase.}
\label{tab:hyperparams_stages}
\end{table}

%% file: sections/appendix/figures/training_curves.tex
\begin{figure}[H]
\centering
\includegraphics[width=0.95\textwidth]{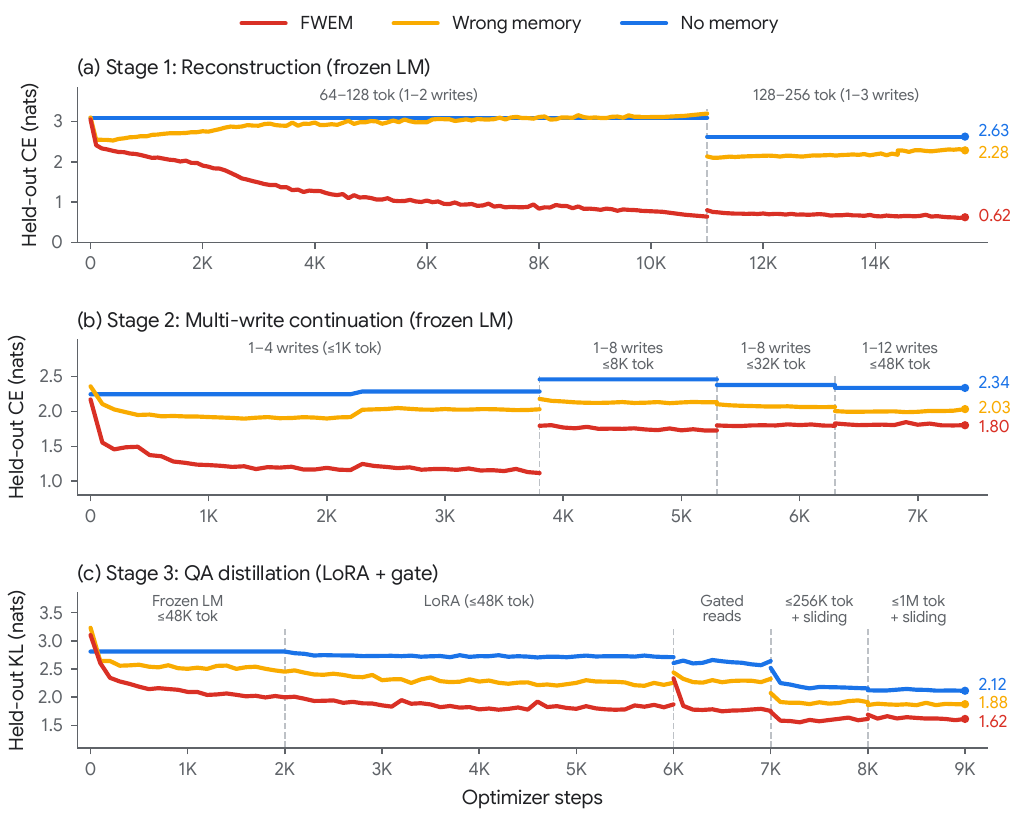}
\caption{\textbf{Held-out loss across all three training stages.} Target-memory loss compared
against mismatched-memory and no-memory controls on held-out text across Stages 1--3. FWEM
maintains a consistent retrieval margin below both controls as store depth scales from single
passages to 1M-token streams.}
\label{fig:training_curves}
\end{figure}

%% file: sections/appendix/adtl_eval_detail.tex
Table~\ref{tab:benchmarks} lists context lengths, sample counts, output caps, and metrics for all eight benchmarks.

\input{sections/appendix/tables/benchmarks}

For capability retention (Table~\ref{tab:retention}), we evaluate full MMLU (14,042 items), GSM8K (1,319 items), and IFEval (541 prompts across 25 verifiers) with an empty memory.

\paragraph{Baseline Settings.} StreamingLLM (8K + GDN) keeps 64 attention sinks and a RoPE-shifted 8,192-token KV cache in the 8 GQA layers, while all 24 GDN layers carry the continuous GDN state. Iterative summary updates a 1,024-token summary every 4,096 tokens zero-shot. Full context (YaRN) uses 2$\times$ scaling at 512K and 4$\times$ scaling up to 1.01M tokens.

\paragraph{4B Peer Verification.}
Table~\ref{tab:repro} verifies full-context parity with \citet{zweiger2026fastkv} and checks our reproduction setup against reported scores.

\input{sections/appendix/tables/repro}

Output audits confirm that the long-horizon failures of these baselines reflect model limits rather than evaluation bugs. Doc-to-LoRA beats its no-document control on short 1--2 chunk inputs (40.9 on QuALITY and 18.7 on QASPER), before its official multi-chunk LoRA stacking causes repetition loops by 60K tokens. Similarly, LCLM~16$\times$ tracks its published scores at 25K--60K tokens (Table~\ref{tab:repro}) before breaking down past its latent training length at 512K--1.5M tokens.

%% file: sections/appendix/tables/benchmarks.tex
\begin{table}[H]
\centering
\footnotesize
\renewcommand{\arraystretch}{1.08}
\setlength{\tabcolsep}{0pt}
\begin{tabular*}{\textwidth}{@{\extracolsep{\fill}}llccll@{}}
\toprule
Benchmark & Length & Samples & Max tok & Metric & Context \\
\midrule
BABILong QA1--5 \citep{kuratov2024babilong} & 8K--512K & 100 / task & 20 & Exact match & 8K window \\
RULER MK1--3, S-NIAH \citep{hsieh2024ruler} & 8K--512K & 100 / task & 128 & Exact match & 8K window \\
RULER Distance (S-NIAH 2) & 512K & 50 / dist & 128 & Exact match & 8K window \\
LongMemEval-S / M \citep{wu2025longmemeval} & 115K / 1.5M & 500 / 500 & 500 & Nemotron-120B judge & 8K window \\
LongHealth \citep{adams2025longhealth} & 60K & 400 & 2,048 & MCQ accuracy & Zero context \\
NarrativeQA \citep{kocisky2018narrativeqa} & 25K & 200 & 128 & Word F1 & 8K window \\
QuALITY \citep{pang2022quality} & 6K & 894 & 2,048 & MCQ accuracy & Zero context \\
QASPER \citep{dasigi2021qasper} & 5K & 1,005 & 2,048 & Word F1 & Zero context \\
\bottomrule
\end{tabular*}
\caption{\textbf{Evaluation benchmark specifications.} Context lengths, sample counts, output token
caps, and metrics across all eight benchmarks. Every model uses greedy non-thinking decoding and
shared prompts.}
\label{tab:benchmarks}
\end{table}

%% file: sections/appendix/tables/repro.tex
\begin{table}[H]
\centering
\footnotesize
\renewcommand{\arraystretch}{1.08}
\setlength{\tabcolsep}{0pt}
\begin{tabular*}{\textwidth}{@{\extracolsep{\fill}}llllcc@{}}
\toprule
Method & Benchmark & Model & Reference & Reported & Ours (95\% CI) \\
\midrule
\multicolumn{6}{@{}l}{\textit{Full-context parity}} \\
Full context & QuALITY & Qwen3-4B & \citet{zweiger2026fastkv} & 71.1 & 71.2 [68.9, 73.3] \\
Full context & QASPER & Qwen3-4B & \citet{zweiger2026fastkv} & 44.4 & 44.5 [42.9, 46.1] \\
Full context & LongHealth & Qwen3-4B-Instruct-2507 & \citet{zweiger2026fastkv} & 80.3 & 80.8 [77.8, 83.5] \\
\midrule[0.75pt]
\multicolumn{6}{@{}l}{\textit{4B rival checks (our greedy harness)}} \\
AM-fast (50$\times$) & QuALITY & Qwen3-4B-Instruct-2507\textsuperscript{1} & \citet{zweiger2026fastkv} & 58.2 & 57.6 [54.4, 61.0] \\
LCLM 16$\times$ & NarrativeQA & Qwen3-4B-Instruct-2507 & \citet{li2026end} & 26.1 & 23.7 [19.6, 27.6] \\
LCLM 16$\times$ & LongHealth & Qwen3-4B-Instruct-2507 & \citet{li2026end} & 66.2 & 61.5 [57.5, 65.8] \\
\bottomrule
\end{tabular*}
\caption{\textbf{Protocol and rival reproduction check.} Published scores compared against our
harness with 95\% bootstrap confidence intervals. Full-context baselines match
\citet{zweiger2026fastkv} within 0.5 points, and rival checkpoints track reported scores closely
under greedy decoding. $\delta$-mem and Doc-to-LoRA do not publish evicted-context 4B scores on
these benchmarks; we run both with their official code and checkpoints and verify them via
short-document gains and raw output audits. \textsuperscript{1}Fig.~1 reports Qwen3-4B; our
harness evaluates Qwen3-4B-Instruct-2507 with their released budget file.}
\label{tab:repro}
\end{table}

%% file: sections/appendix/extend_res.tex
\subsection{BABILong Breakdown and Scaling}

Table~\ref{tab:babilong_breakdown} reports zero-shot BABILong QA1--QA5 accuracy at 128K and 512K and Figure~\ref{fig:context_scaling} plots QA1 accuracy and peak VRAM from 8K to 512K.

\input{sections/appendix/tables/babilong-breakdown}

\input{sections/appendix/figures/context_scaling}

\subsection{RULER Scaling}

Table~\ref{tab:published_ruler} compares Qwen3.5-4B RULER S-NIAH scaling against the 3B scratch baselines of \citet{tandon2025ttte2e}. Published all-local Titan-Llama shows the same drop, while MoNe performs well only after meta-training directly on synthetic RULER tasks, as explained in Appendix~\ref{app:faq}.

\input{sections/appendix/tables/published-ruler}

\subsection{Qualitative Examples}
Tables~\ref{tab:qual_comparisons}--\ref{tab:qual_failures} illustrate baseline comparisons from 60K to 1.19M tokens, additional verbatim FWEM traces across benchmarks, and representative failure modes along with LLM-written diagnoses.

\input{sections/appendix/tables/qualitative-appendix}

%% file: sections/appendix/tables/babilong-breakdown.tex
\begin{table}[H]
\centering
\footnotesize
\renewcommand{\arraystretch}{1.08}
\setlength{\tabcolsep}{0pt}
\begin{tabular*}{\textwidth}{@{\extracolsep{\fill}}lcccccccccccc@{}}
\toprule
& \multicolumn{6}{c}{128K tokens} & \multicolumn{6}{c}{512K tokens} \\
\cmidrule(lr){2-7} \cmidrule(lr){8-13}
Method & QA1 & QA2 & QA3 & QA4 & QA5 & Mean\,$\uparrow$
  & QA1 & QA2 & QA3 & QA4 & QA5 & Mean\,$\uparrow$ \\
\midrule
\multicolumn{13}{@{}l}{\textit{Qwen3.5-4B}} \\
No document & 0.0 & 0.0 & 8.0 & 12.0 & 9.0 & 5.8
  & 0.0 & 0.0 & 8.0 & 12.0 & 9.0 & 5.8 \\
Full context (YaRN) & 54.0 & 39.0 & 25.0 & 57.0 & 63.0 & 47.6
  & 14.0 & 13.0 & 19.0 & 43.0 & 62.0 & 30.2 \\
\midrule
Recent window (8K) & 15.0 & 7.0 & 29.0 & 23.0 & 51.0 & 25.0
  & 3.0 & 5.0 & 22.0 & 19.0 & 28.0 & 15.4 \\
StreamingLLM (8K+GDN) & 17.0 & \textbf{15.0} & \textbf{32.0} & \textbf{30.0} & 45.0 & 27.8
  & 3.0 & \textbf{13.0} & 23.0 & \textbf{25.0} & 30.0 & 18.8 \\
Iterative summary & 16.0 & 9.0 & \textbf{32.0} & 22.0 & 53.0 & 26.4
  & 3.0 & 6.0 & \textbf{26.0} & 21.0 & 31.0 & 17.4 \\
FWEM (ours) & \textbf{24.0} & 6.0 & 29.0 & 29.0 & \textbf{54.0} & \textbf{28.4}
  & \textbf{14.0} & 8.0 & 21.0 & 23.0 & \textbf{42.0} & \textbf{21.6} \\
\midrule[0.75pt]
\multicolumn{13}{@{}l}{\textit{Qwen3-4B-Instruct-2507 (our harness)}} \\
No document & 0.0 & 0.0 & 30.0 & 27.0 & 15.0 & 14.4
  & 0.0 & 0.0 & 30.0 & 27.0 & 15.0 & 14.4 \\
Full context (262K) & 46.0 & 18.0 & 22.0 & 57.0 & 78.0 & 44.2
  & 8.0\textsuperscript{1} & 13.0\textsuperscript{1} & 12.0\textsuperscript{1} & 17.0\textsuperscript{1} & 67.0\textsuperscript{1} & 23.4\textsuperscript{1} \\
\midrule
Recent window (8K) & 16.0 & 5.0 & 29.0 & 21.0 & 45.0 & 23.2
  & 2.0 & 0.0 & 10.0 & 18.0 & 26.0 & 11.2 \\
$\delta$-mem & 18.0 & 11.0 & 37.0 & 27.0 & 59.0 & 30.4
  & 3.0 & 6.0 & 27.0 & 23.0 & 42.0 & 20.2 \\
Doc-to-LoRA & 0.0 & 0.0 & 0.0 & 0.0 & 0.0 & 0.0
  & 0.0 & 0.0 & 0.0 & 0.0 & 0.0 & 0.0 \\
LCLM 16$\times$ & 6.0 & 8.0 & 26.0 & 27.0 & 35.0 & 20.4
  & 0.0 & 0.0 & 1.0 & 0.0 & 1.0 & 0.4 \\
AM-fast (50$\times$) & 25.0 & 23.0 & 18.0 & 44.0 & 64.0 & 34.8
  & -- & -- & -- & -- & -- & -- \\
\bottomrule
\end{tabular*}
\caption{\textbf{Per-task BABILong QA1--QA5 breakdown.} Greedy accuracy across 100 samples per task
and length, with the best $\mathcal{O}(1)$ score on Qwen3.5-4B in bold. FWEM leads the five-task
average on Qwen3.5-4B at both 128K and 512K tokens. \textsuperscript{1}Native 262K cap without YaRN; keeps last 262K tokens.}
\label{tab:babilong_breakdown}
\end{table}

%% file: sections/appendix/figures/context_scaling.tex
\begin{figure}[H]
\centering
\includegraphics[width=0.60\textwidth]{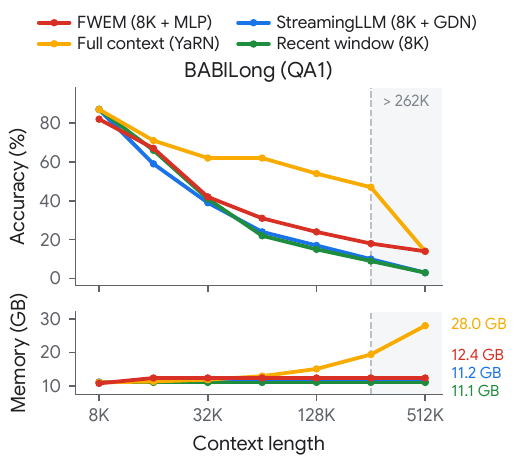}
\caption{\textbf{BABILong QA1 accuracy and GPU memory from 8K to 512K tokens.} Comparison of FWEM
against full context (YaRN) and $\mathcal{O}(1)$ baselines on Qwen3.5-4B. FWEM keeps peak memory
flat at 12.4~GB and matches YaRN full-context accuracy at 512K (14.0\%) while using 2.3$\times$
less memory.}
\label{fig:context_scaling}
\end{figure}

%% file: sections/appendix/tables/published-ruler.tex
\begin{table}[H]
\centering
\footnotesize
\renewcommand{\arraystretch}{1.08}
\setlength{\tabcolsep}{10pt}
\begin{tabular}{@{}lcccccc@{}}
\toprule
Method & State & 8K\,$\uparrow$ & 16K\,$\uparrow$ & 32K\,$\uparrow$ & 64K\,$\uparrow$ & 128K\,$\uparrow$ \\
\midrule
\multicolumn{7}{@{}l}{\textit{3B scratch \citep{tandon2025ttte2e}}} \\
Full attention & $\mathcal{O}(N)$ & 88 & 88 & 89 & 94 & 83 \\
\midrule
SWA (8K) & $\mathcal{O}(1)$ & 86 & 45 & 26 & 13 & 6 \\
Mamba-2 & $\mathcal{O}(1)$ & 92 & 43 & 26 & 12 & 5 \\
Gated DeltaNet (GDN) & $\mathcal{O}(1)$ & 97 & 46 & 25 & 12 & 5 \\
TTT-E2E\textsuperscript{1} & $\mathcal{O}(1)$ & 92 & 44 & 25 & 13 & 5 \\
\midrule[0.75pt]
\multicolumn{7}{@{}l}{\textit{Qwen3.5-4B (our harness)}} \\
Full context (YaRN) & $\mathcal{O}(N)$ & 100 & 100 & 100 & 100 & 100 \\
\midrule
Window (8K, no GDN) & $\mathcal{O}(1)$ & 100 & 53 & 28 & 15 & 7 \\
StreamingLLM (8K+GDN) & $\mathcal{O}(1)$ & 100 & 53 & 27 & 15 & 7 \\
FWEM (ours) & $\mathcal{O}(1)$ & 100 & 53 & 28 & 15 & 7 \\
\bottomrule
\end{tabular}
\caption{\textbf{RULER S-NIAH scaling across $\mathcal{O}(1)$ memories.} Mean S-NIAH 1--3 accuracy
from 8K to 128K tokens. General-purpose $\mathcal{O}(1)$ memories drop to the 8K window floor on
verbatim random-key lookup, and all three Qwen3.5-4B $\mathcal{O}(1)$ methods shown score 3\% at 512K.
\textsuperscript{1}Uses test-time gradients.}
\label{tab:published_ruler}
\end{table}

%% file: sections/appendix/tables/qualitative-appendix.tex

\begin{table}[H]
\centering
\begingroup
\definecolor{qtpink}{HTML}{FFCFCF}
\DeclareRobustCommand{\qtappchip}[1]{\tcbox[on line, colback=qtpink, colframe=qtpink, boxrule=0pt,
  arc=2.0pt, boxsep=0pt, left=2.0pt, right=2.0pt, top=0.4pt, bottom=0.4pt]{%
  \rule[-0.34ex]{0pt}{1.65ex}\fontsize{6}{7.4}\selectfont\gsans\sansmath\textcolor{black}{$#1$}}}
\scriptsize
\linespread{1.15}\selectfont
\setlength{\tabcolsep}{0pt}
\begin{tabular*}{\textwidth}{@{\extracolsep{\fill}}%
  >{\raggedright\arraybackslash}p{0.21\textwidth}%
  >{\raggedright\arraybackslash}p{0.22\textwidth}%
  >{\raggedright\arraybackslash}p{0.17\textwidth}%
  >{\raggedright\arraybackslash}p{0.17\textwidth}%
  >{\raggedright\arraybackslash}p{0.18\textwidth}@{}}
\toprule
Benchmark, Query \& Ground Truth & FWEM (ours) & Window / StreamingLLM & Full context (YaRN) & 4B Rivals (Qwen3-4B) \\
\midrule
\textbf{LongMemEval-M} (1.19M, 289 wr.)\newline
Q: How much weight have I lost since going to the gym consistently?\newline
\textbf{GT:} 10 pounds
& \qtappchip{m_1\dots m_7}\;I have lost \qtappchip{m_8\dots m_{10}}\;10 pounds since I started going to the gym consistently.
& \textbf{Win:} ``...no information about you going to the gym...''\newline
  \textbf{Str:} ``...no mention of you starting to go to the gym...''
& ``I don't have access to your personal health data, gym records...''
& \textbf{$\delta$-mem:} ``I don't have access...''\newline
  \textbf{D2L:} \textit{garbled tokens}\newline
  \textbf{LCLM:} ``\textasciigrave\textasciigrave\textasciigrave'' \\
\midrule
\textbf{LongMemEval-M} (1.13M, 273 wr.)\newline
Q: How many days ago did I buy a smoker?\newline
\textbf{GT:} 10 days ago
& \qtappchip{m_1\dots m_4}\;I bought a smoker \qtappchip{m_5\dots m_7}\;10 days ago.
& \textbf{Win / Str:} ``...no mention of you buying a smoker.''
& ``You bought the smoker 1 week ago (7 days ago).''
& \textbf{$\delta$-mem:} ``I don't have information...''\newline
  \textbf{D2L:} \textit{garbled tokens}\newline
  \textbf{LCLM:} ``\textasciigrave\textasciigrave\textasciigrave'' \\
\midrule
\textbf{LongMemEval-S} (117K, 27 wr.)\newline
Q: What was the airline that I flied with on Valentine's day?\newline
\textbf{GT:} American Airlines
& \qtappchip{m_1\dots m_5}\;I flew \qtappchip{m_6\dots m_{45}}\;with \qtappchip{m_{46}\dots m_{47}}\;American Airlines on Valentine's Day.
& \textbf{Win / Str:} ``...no mention of you flying on Valentine's Day...''
& ``...no mention of you flying on Valentine's Day (Feb 14th)...''
& \textbf{$\delta$-mem / AM:} refuses\newline
  \textbf{D2L:} \textit{garbled tokens}\newline
  \textbf{LCLM:} ``...American Airlines...'' \\
\midrule
\textbf{LongMemEval-S} (116K, 27 wr.)\newline
Q: How many different types of food delivery services have I used recently?\newline
\textbf{GT:} 3
& \qtappchip{m_1\dots m_7}\;I have used \qtappchip{m_8\dots m_{12}}\;3 different types of food delivery services recently: Uber Eats, \qtappchip{m_{13}\dots m_{19}}\;Grubhub, and DoorDash.
& \textbf{Win / Str:} ``...no mention of you using any food delivery services.''
& ``...you have mentioned using two different types of food delivery services...''
& \textbf{$\delta$-mem / AM:} refuses\newline
  \textbf{D2L:} \textit{garbled tokens}\newline
  \textbf{LCLM:} ``...two different types...'' \\
\midrule
\textbf{BABILong QA1} (502K, 121 wr.)\newline
Q: Where is John?\newline
\textbf{GT:} office
& \qtappchip{m_1\dots m_4}\;The most recent location of John \qtappchip{m_5\dots m_6}\;is \qtappchip{m_7\dots m_{10}}\;the office.
& \textbf{Win / Str:} ``The most recent location of John is not mentioned...''
& ``...John is not a character with a specific location mentioned.''
& \textbf{$\delta$-mem:} ``not mentioned''\newline
  \textbf{D2L:} \textit{garbled tokens}\newline
  \textbf{LCLM:} \textit{(empty output)} \\
\midrule
\textbf{BABILong QA5} (502K, 121 wr.)\newline
Q: Who gave the football to Jeff?\newline
\textbf{GT:} Bill
& \qtappchip{m_1\dots m_4}\;Bill
& \textbf{Win / Str:} ``No one''
& ``Fred''
& \textbf{$\delta$-mem:} ``Fred''\newline
  \textbf{D2L:} \textit{garbled tokens}\newline
  \textbf{LCLM:} \textit{(empty output)} \\
\midrule
\textbf{LongHealth} (60.7K, evicted)\newline
Q: Mr.\ Nilsson's Gamma-GT levels from Mar to Jul 2008?\newline
\textbf{GT:} B (Decreased significantly)
& \qtappchip{m_1\dots m_4}\;B
& \textbf{Win / Str:} reads distractor patient (Hilary Sanders); refuses
& ``D'' (Were not measured in Mar 2008)
& \textbf{$\delta$-mem:} ``110 and 100. A''\newline
  \textbf{D2L:} ``Vec and V V V...''\newline
  \textbf{LCLM:} ``D'' \;\textbf{AM:} refuses \\
\midrule
\textbf{NarrativeQA} (61.9K, 14 wr.)\newline
Q: Who kills the farmer with a screwdriver?\newline
\textbf{GT:} Bill
& \qtappchip{m_1\dots m_4}\;Bill
& \textbf{Win / Str:} ``No one''
& ``No one''
& \textbf{$\delta$-mem:} ``killed by a screwdriver''\newline
  \textbf{D2L:} \textit{garbled tokens}\newline
  \textbf{LCLM:} ``Bill kills...'' \;\textbf{AM:} ``No one'' \\
\bottomrule
\end{tabular*}
\caption{\textbf{Side-by-side exemplars on evicted long-context queries.} Memory tokens are
highlighted (\protect\qtappchip{m_1\dots m_k}). GT = ground truth, wr. = writes of 4K tokens, Win = Recent
window, Str = StreamingLLM, D2L =  Doc-to-LoRA, AM = AM-fast. FWEM recovers evicted facts from
60K--1.19M tokens while window baselines refuse, D2L outputs garbled tokens by 60K, and LCLM
collapses past 262K.}
\label{tab:qual_comparisons}
\endgroup
\end{table}

\begin{table}[H]
\centering
\begingroup
\definecolor{qtpink}{HTML}{FFCFCF}
\DeclareRobustCommand{\qtappchip}[1]{\tcbox[on line, colback=qtpink, colframe=qtpink, boxrule=0pt,
  arc=2.0pt, boxsep=0pt, left=2.0pt, right=2.0pt, top=0.4pt, bottom=0.4pt]{%
  \rule[-0.34ex]{0pt}{1.65ex}\fontsize{6}{7.4}\selectfont\gsans\sansmath\textcolor{black}{$#1$}}}
\newcommand{\qtapphdr}[2]{%
  \noindent\underline{\textbf{\textsc{#1}}}~{\scriptsize(#2)}\par\vspace{2pt}}
\scriptsize
\linespread{1.16}\selectfont
\setlength{\tabcolsep}{0pt}
\begin{tabular*}{\textwidth}{@{\extracolsep{\fill}}%
  >{\raggedright\arraybackslash}p{0.48\textwidth}%
  >{\raggedright\arraybackslash}p{0.48\textwidth}@{}}
\toprule
\qtapphdr{LongMemEval-M}{1.18M tokens, 287 writes}
\textbf{Q:} How many graduation ceremonies have I attended in the past three months?\par\vspace{1.5pt}
\textbf{A:} \qtappchip{m_1\dots m_5}\;I have attended \qtappchip{m_6\dots m_8}\;3 graduation ceremonies in the past three months.\par\vspace{1.5pt}
\textbf{Ground truth:} 3
&
\qtapphdr{LongHealth}{54.3K tokens, 100\% evicted}
\textbf{Q:} How long ago was Mr.\ Doe's adjuvant radiotherapy completed before the Provox voice prosthesis issue?\par\vspace{1.5pt}
Options: (A) Immediately \; (B) 2 wks \; (C) 4 wks \; (D) 6 wks \; (E) 8 wks\par\vspace{1.5pt}
\textbf{A:} \qtappchip{m_1\dots m_3}\;D\par\vspace{1.5pt}
\textbf{Ground truth:} (D) 6 weeks \\
\midrule
\qtapphdr{BABILong QA1}{493K tokens, 119 writes}
\textbf{Q:} Where is Sandra?\par\vspace{1.5pt}
\textbf{A:} \qtappchip{m_1\dots m_4}\;The most recent location of Sandra \qtappchip{m_5\dots m_7}\;is \qtappchip{m_8\dots m_{11}}\;the kitchen.\par\vspace{1.5pt}
\textbf{Ground truth:} kitchen
&
\qtapphdr{NarrativeQA}{31.6K tokens, 6 writes}
\textbf{Q:} What relation to Ruth Anvoy is Lady Coxon?\par\vspace{1.5pt}
\textbf{A:} \qtappchip{m_1\dots m_4}\;Lady Coxon is Ruth Anvoy's aunt.\par\vspace{1.5pt}
\textbf{Ground truth:} Lady Coxon is Ruth's aunt. \\
\midrule
\qtapphdr{BABILong QA5}{504K tokens, 122 writes}
\textbf{Q:} Who gave the apple to Mary?\par\vspace{1.5pt}
\textbf{A:} \qtappchip{m_1\dots m_7}\;Fred\par\vspace{1.5pt}
\textbf{Ground truth:} Fred
&
\qtapphdr{QASPER}{18.0K tokens, 100\% evicted}
\textbf{Q:} What evaluation metrics did look at?\par\vspace{1.5pt}
\textbf{A:} \qtappchip{m_1\dots m_{64}}\;Accuracy, Precision, Recall, F1-Score, \qtappchip{m_{65}\dots m_{94}}\;and ROC-AUC.\par\vspace{1.5pt}
\textbf{Ground truth:} precision, recall, F1, accuracy (plus latency/resources) \\
\bottomrule
\end{tabular*}
\caption{\textbf{Additional FWEM exemplars across six benchmarks.} Memory tokens are highlighted
(\protect\qtappchip{m_1\dots m_k}). Short multiple-choice questions use 3--4 prefix reads, while
open-ended technical questions use longer multi-burst reads.}
\label{tab:qual_more}
\endgroup
\end{table}

\begin{table}[H]
\centering
\begingroup
\definecolor{qtpink}{HTML}{FFCFCF}
\DeclareRobustCommand{\qtappchip}[1]{\tcbox[on line, colback=qtpink, colframe=qtpink, boxrule=0pt,
  arc=2.0pt, boxsep=0pt, left=2.0pt, right=2.0pt, top=0.4pt, bottom=0.4pt]{%
  \rule[-0.34ex]{0pt}{1.65ex}\fontsize{6}{7.4}\selectfont\gsans\sansmath\textcolor{black}{$#1$}}}
\scriptsize
\linespread{1.15}\selectfont
\setlength{\tabcolsep}{0pt}
\begin{tabular*}{\textwidth}{@{\extracolsep{\fill}}%
  >{\raggedright\arraybackslash}p{0.16\textwidth}%
  >{\raggedright\arraybackslash}p{0.25\textwidth}%
  >{\raggedright\arraybackslash}p{0.34\textwidth}%
  >{\raggedright\arraybackslash}p{0.21\textwidth}@{}}
\toprule
Failure Mode & Benchmark, Query \& Ground Truth & Verbatim FWEM Output & LLM Diagnosis \\
\midrule
Superposition interference
& \textbf{BABILong QA1} (496K, 120 wr.)\newline
  Q: Where is Daniel?\newline
  \textbf{GT:} office
& \qtappchip{m_1\dots m_4}\;The most recent location of Daniel \qtappchip{m_5\dots m_9}\;is in the kitchen.
& The gate reads 9 times, but 120 overlapping writes mix Daniel with another location. \\
\midrule
Temporal / numeric drift
& \textbf{LongMemEval-M} (1.13M, 273 wr.)\newline
  Q: How long have I been using my Fitbit Charge 3?\newline
  \textbf{GT:} 9 months
& \qtappchip{m_1\dots m_5}\;I've been using my Fitbit Charge 3 for \qtappchip{m_6}\;about 2 years now.
& The gate reads before the duration, but 273 writes blur the exact value. \\
\midrule
Count drift
& \textbf{LongMemEval-S} (114K, 26 wr.)\newline
  Q: How many largemouth bass did I catch with Alex before the 7/22 trip?\newline
  \textbf{GT:} 7
& \qtappchip{m_1\dots m_4}\;I caught \qtappchip{m_5\dots m_6}\;10 largemouth bass with Alex on the earlier fishing trip to Lake Michigan.
& The gate reads before the number, but superposition returns the wrong count. \\
\midrule
Refusal under store depth
& \textbf{LongMemEval-M} (1.15M, 279 wr.)\newline
  Q: What company is Rachel currently working at?\newline
  \textbf{GT:} TechCorp
& \qtappchip{m_1\dots m_5}\;Based on the conversation history provided, there is no mention of Rachel's current employer. The text only states \qtappchip{m_6}\;that she is an ``old colleague...''
& The store loses the rare name after 279 writes. FWEM refuses instead of guessing ($\delta$-mem invents ``Harmony Hearts''). \\
\midrule
Entity substitution
& \textbf{NarrativeQA} (36.9K, 8 wr.)\newline
  Q: Where in Pennsylvania was Buck Rodgers investigating reports?\newline
  \textbf{GT:} Wyoming Valley
& \qtappchip{m_1\dots m_4}\;New \qtappchip{m_5}\;York
& The model reads 5 times, then falls back to a common place name. \\
\midrule
Verbatim lookup boundary
& \textbf{RULER Multi-Value} (524K, 126 wr.)\newline
  Q: What are all the special magic numbers for loyal-cushion?\newline
  \textbf{GT:} 8736242, 2351352, 8169659, 7474561
& \qtappchip{m_1\dots m_3}\;Based on the provided text, there are no special magic numbers mentioned for ``loyal-cushion''. The text you provided is a long \qtappchip{m_4\dots m_{67}}\;excerpt \qtappchip{m_{68}\dots m_{72}}\;from a \qtappchip{m_{73}}\;novel (\ldots mining, a stagecoach accident, and a woman named Cota)\ldots
& The gate reads 93 times and recovers the story gist. The store cannot copy random 7-digit numbers verbatim. \\
\bottomrule
\end{tabular*}
\caption{\textbf{Failure exemplars and the verbatim lookup boundary.} Memory tokens are
highlighted (\protect\qtappchip{m_1\dots m_k}). GT =  ground truth; wr. = writes of 4K tokens. An LLM writes
each diagnosis from the trace. The gate still reads before the answer slot, so dense write overlap
limits recall rather than read control.}
\label{tab:qual_failures}
\endgroup
\end{table}

%% file: sections/appendix/more_interp.tex
\subsection{Extended Gate Threshold Sweep}

Table~\ref{tab:gate_sweep} sweeps five gate thresholds from $\tau = -0.5$ to $\tau = +0.5$ with fixed weights. Again, lower thresholds add reads without raising accuracy, while higher thresholds cut reads at the cost of evicted recall on 512K BABILong and LongHealth (while slightly helping short-document scores).

\input{sections/appendix/tables/gate-sweep}

\subsection{Gate Calibration and Task Adaptation}

Table~\ref{tab:gate_calibration} reports opening read probabilities and mean reads at $\tau = 0$. Opening read probability rises monotonically with context length on BABILong QA1--QA5 and RULER S-NIAH. Across tasks, mean reads range from 0.0 to 40.2. On short evicted documents, QuALITY triggers few reads on brief MCQ answers, while QASPER produces overly long answers.

\input{sections/appendix/tables/gate-calibration}

\subsection{Memory Geometry and Token Projections}

Figure~\ref{fig:store_geometry} analyzes write vectors in the 10,240-neuron memory on held-out streams. Writes separate cleanly by domain, but 126 sequential writes overlap heavily across the same neurons, limiting verbatim needle recall.

\input{sections/appendix/figures/store-geometry}

Table~\ref{tab:memory_tokens} projects emitted memory tokens onto Qwen3.5-4B's input embeddings. Across 154 reads, none of the top-5 nearest vocabulary tokens match the next eight generated words, illustrating that memory tokens act as non-lexical latent vectors.

\input{sections/appendix/tables/memory-tokens}

%% file: sections/appendix/tables/gate-sweep.tex
\begin{table}[H]
\centering
\footnotesize
\renewcommand{\arraystretch}{1.08}
\begin{minipage}[t]{0.48\textwidth}
\centering
\setlength{\tabcolsep}{0pt}
\textit{(a) Sliding window (8K)}\\[3pt]
\begin{tabular*}{\linewidth}[t]{@{\extracolsep{\fill}}lcccc@{}}
\toprule
$\tau$ & NarrQA\,$\uparrow$ & BBL 128K\,$\uparrow$ & BBL 512K\,$\uparrow$ & Reads \\
\midrule
$-0.5$ & 20.5 & 22.0 & 11.0 & 41.9 \\
$-0.3$ & 20.4 & 23.0 & 12.0 & 17.5 \\
$0.0$ (ours) & \textbf{21.5} & \textbf{24.0} & \textbf{14.0} & 10.6 \\
$+0.3$ & 21.0 & 22.0 & 13.0 & 5.1 \\
$+0.5$ & 20.6 & \textbf{24.0} & 13.0 & 3.1 \\
\bottomrule
\end{tabular*}
\end{minipage}
\hfill
\begin{minipage}[t]{0.48\textwidth}
\centering
\setlength{\tabcolsep}{0pt}
\textit{(b) Evicted document (zero context)}\\[3pt]
\begin{tabular*}{\linewidth}[t]{@{\extracolsep{\fill}}lcccc@{}}
\toprule
$\tau$ & QuALITY\,$\uparrow$ & LHealth\,$\uparrow$ & QASPER\,$\uparrow$ & Reads \\
\midrule
$-0.5$ & 39.6 & 45.0 & 13.3 & 16.5 \\
$-0.3$ & 38.8 & 45.0 & 13.5 & 12.6 \\
$0.0$ (ours) & 39.9 & \textbf{45.2} & 13.4 & 9.0 \\
$+0.3$ & 41.1 & 43.0 & 14.1 & 5.0 \\
$+0.5$ & \textbf{41.4} & 43.0 & \textbf{14.3} & 2.4 \\
\bottomrule
\end{tabular*}
\end{minipage}
\caption{\textbf{Inference-time gate threshold sweep.} Accuracy and mean read counts (BABILong
512K in (a), LongHealth in (b)) for fixed weights across five gate thresholds $\tau$ in (a) 8K
window and (b) zero-context settings, with the best accuracy per column in bold. The trained
threshold $\tau = 0$ achieves the strongest overall balance of accuracy and read cost without
post-hoc tuning.}
\label{tab:gate_sweep}
\end{table}

%% file: sections/appendix/tables/gate-calibration.tex
\begin{table}[H]
\centering
\footnotesize
\renewcommand{\arraystretch}{1.08}
\begin{minipage}[t]{0.49\textwidth}
\centering
\setlength{\tabcolsep}{0pt}
\textit{(a) BABILong QA1 eviction calibration}\\[3pt]
\begin{tabular*}{\linewidth}[t]{@{\extracolsep{\fill}}lrccccc@{}}
\toprule
Length & Writes & Window & Full & FWEM\,$\uparrow$ & Gate & Reads \\
\midrule
8K & 0 & \textbf{87.0} & 87.0 & 82.0 & 0.29 & 0.0 \\
16K & 2 & 66.0 & 71.0 & \textbf{67.0} & 0.38 & 2.3 \\
32K & 6 & 41.0 & 62.0 & \textbf{42.0} & 0.47 & 7.4 \\
64K & 14 & 22.0 & 62.0 & \textbf{31.0} & 0.53 & 7.4 \\
128K & 30 & 15.0 & 54.0 & \textbf{24.0} & 0.54 & 7.1 \\
256K & 62 & 9.0 & 47.0 & \textbf{18.0} & 0.58 & 9.9 \\
512K & 126 & 3.0 & 14.0 & \textbf{14.0} & 0.59 & 10.6 \\
\bottomrule
\end{tabular*}
\end{minipage}
\hfill
\begin{minipage}[t]{0.47\textwidth}
\centering
\setlength{\tabcolsep}{0pt}
\textit{(b) Cross-task read adaptation at $\tau = 0$}\\[3pt]
\begin{tabular*}{\linewidth}[t]{@{\extracolsep{\fill}}llccc@{}}
\toprule
Benchmark & Context & Gate & Reads & Tokens \\
\midrule
BABILong 8K & In-window & 0.29 & 0.0 & 9.4 \\
QuALITY & Zero context & 0.50 & 2.5 & 2.3 \\
NarrativeQA & 8K window & 0.64 & 7.2 & 5.7 \\
LongHealth & Zero context & 0.54 & 9.0 & 24.0 \\
BABILong 512K & 8K window & 0.59 & 10.6 & 9.6 \\
LongMemEval-S & 8K window & 0.66 & 14.9 & 42.6 \\
LongMemEval-M & 8K window & 0.68 & 15.2 & 41.7 \\
QASPER & Zero context & 0.83 & 40.2 & 83.1 \\
\bottomrule
\end{tabular*}
\end{minipage}
\caption{\textbf{Gate calibration and cross-task read adaptation.} Opening read probability and
mean memory reads at $\tau = 0$ for (a) BABILong QA1 length scaling, with the best $\mathcal{O}(1)$
accuracy in bold, and (b) the main QA benchmarks. Without length features, gate probability rises
monotonically with evicted writes and adapts reads from 0.0 to 40.2 across tasks.}
\label{tab:gate_calibration}
\end{table}

%% file: sections/appendix/figures/store-geometry.tex
\begin{figure}[H]
\centering
\includegraphics[width=0.62\textwidth]{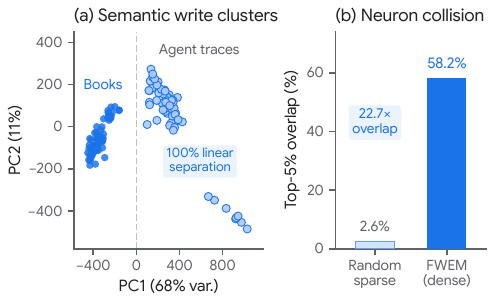}
\caption{\textbf{Memory-store write geometry and neuron collision.} (a)~2D PCA of 128 write vectors
across books and agent traces; (b)~pairwise top-5\% neuron Jaccard overlap across a 126-write stream.
Writes separate domains linearly, but dense additive updates collide at 58.2\% overlap
(22.7$\times$ random), explaining interference at high write counts.}
\label{fig:store_geometry}
\end{figure}

%% file: sections/appendix/tables/memory-tokens.tex
\begin{table}[H]
\centering
\footnotesize
\renewcommand{\arraystretch}{1.08}
\setlength{\tabcolsep}{12pt}
\begin{tabular}{@{}lll@{}}
\toprule
Answer so far & Top-5 nearest embeddings & Next generated words \\
\midrule
{[start]} & (n, cognitive, ist, windows, oit & Lady Coxon is Ruth Anvoy's aunt \\
\midrule[0.3pt]
{[start]} & 5, ,, ., ;, () & Bilingual Pivot \\
\midrule[0.3pt]
BLOOM, XL, & ,, ., 5, ;, -- & and T5 \\
\bottomrule
\end{tabular}
\caption{\textbf{Nearest vocabulary embeddings to emitted memory tokens.} Top-5 input-embedding
neighbors by cosine similarity for emitted memory tokens on Qwen3.5-4B. Across 154 reads, zero
top-5 neighbors match any of the next eight generated words, showing that memory tokens are
non-lexical latent vectors.}
\label{tab:memory_tokens}
\end{table}

%% file: fwem.bbl
\begin{thebibliography}{98}
\providecommand{\natexlab}[1]{#1}
\providecommand{\url}[1]{\texttt{#1}}
\expandafter\ifx\csname urlstyle\endcsname\relax
  \providecommand{\doi}[1]{doi: #1}\else
  \providecommand{\doi}{doi: \begingroup \urlstyle{rm}\Url}\fi

\bibitem[Adams et~al.(2025)Adams, Busch, Han, Excoffier, Ortala, L{\"o}ser, Aerts, Kather, Truhn, and Bressem]{adams2025longhealth}
Adams, L., Busch, F., Han, T., Excoffier, J.-B., Ortala, M., L{\"o}ser, A., Aerts, H. J. W.~L., Kather, J.~N., Truhn, D., and Bressem, K.
\newblock {LongHealth}: A question answering benchmark with long clinical documents.
\newblock \emph{Journal of Healthcare Informatics Research}, 9\penalty0 (3):\penalty0 280--296, 2025.
\newblock \doi{10.1007/s41666-025-00204-w}.

\bibitem[Andreas(2022)]{andreas-2022-language}
Andreas, J.
\newblock Language models as agent models.
\newblock In \emph{Findings of the Association for Computational Linguistics: EMNLP 2022}, pp.\  5769--5779. Association for Computational Linguistics, 2022.
\newblock \doi{10.18653/v1/2022.findings-emnlp.423}.
\newblock URL \url{https://aclanthology.org/2022.findings-emnlp.423/}.

\bibitem[Asai et~al.(2024)Asai, Wu, Wang, Sil, and Hajishirzi]{asai2024selfrag}
Asai, A., Wu, Z., Wang, Y., Sil, A., and Hajishirzi, H.
\newblock {Self-RAG}: Learning to retrieve, generate, and critique through self-reflection.
\newblock In \emph{International Conference on Learning Representations}, 2024.
\newblock URL \url{https://openreview.net/forum?id=hSyW5go0v8}.

\bibitem[Atkinson \& Shiffrin(1968)Atkinson and Shiffrin]{atkinson1968human}
Atkinson, R.~C. and Shiffrin, R.~M.
\newblock Human memory: A proposed system and its control processes.
\newblock In \emph{Psychology of Learning and Motivation}, volume~2, pp.\  89--195. Academic Press, 1968.
\newblock \doi{10.1016/S0079-7421(08)60422-3}.

\bibitem[Ba et~al.(2016)Ba, Hinton, Mnih, Leibo, and Ionescu]{ba2016using}
Ba, J., Hinton, G.~E., Mnih, V., Leibo, J.~Z., and Ionescu, C.
\newblock Using fast weights to attend to the recent past.
\newblock In \emph{Advances in Neural Information Processing Systems}, volume~29, pp.\  4331--4339, 2016.
\newblock URL \url{https://proceedings.neurips.cc/paper_files/paper/2016/hash/9f44e956e3a2b7b5598c625fcc802c36-Abstract.html}.

\bibitem[Badertdinov et~al.(2025)Badertdinov, Golubev, Nekrashevich, Shevtsov, Karasik, Andriushchenko, Trofimova, Litvintseva, and Yangel]{badertdinov2025swerebench}
Badertdinov, I., Golubev, A., Nekrashevich, M., Shevtsov, A., Karasik, S., Andriushchenko, A., Trofimova, M., Litvintseva, D., and Yangel, B.
\newblock {SWE}-rebench: An automated pipeline for task collection and decontaminated evaluation of software engineering agents.
\newblock In \emph{Advances in Neural Information Processing Systems}, volume~38, 2025.
\newblock \doi{10.52202/085713-0788}.
\newblock URL \url{https://proceedings.neurips.cc/paper_files/paper/2025/hash/21bec6ace947b1b58967b945c8ac0f10-Abstract-Datasets_and_Benchmarks_Track.html}.
\newblock Datasets and Benchmarks Track.

\bibitem[Bai et~al.(2024)Bai, Lv, Zhang, Lyu, Tang, Huang, Du, Liu, Zeng, Hou, Dong, Tang, and Li]{bai2024longbench}
Bai, Y., Lv, X., Zhang, J., Lyu, H., Tang, J., Huang, Z., Du, Z., Liu, X., Zeng, A., Hou, L., Dong, Y., Tang, J., and Li, J.
\newblock {LongBench}: A bilingual, multitask benchmark for long context understanding.
\newblock In \emph{Proceedings of the 62nd Annual Meeting of the Association for Computational Linguistics (Volume 1: Long Papers)}, pp.\  3119--3137. Association for Computational Linguistics, 2024.
\newblock \doi{10.18653/v1/2024.acl-long.172}.
\newblock URL \url{https://aclanthology.org/2024.acl-long.172/}.

\bibitem[Balestriero \& LeCun(2026)Balestriero and LeCun]{balestriero2026proving}
Balestriero, R. and LeCun, Y.
\newblock Proving and improving the {Platonic} representation hypothesis with {JEPA}s.
\newblock \emph{arXiv preprint arXiv:2610.39302}, 2026.
\newblock URL \url{https://arxiv.org/abs/2610.39302}.

\bibitem[Behrouz et~al.(2025)Behrouz, Zhong, and Mirrokni]{behrouz2025titans}
Behrouz, A., Zhong, P., and Mirrokni, V.
\newblock {Titans}: Learning to memorize at test time.
\newblock In \emph{Advances in Neural Information Processing Systems}, volume~38, pp.\  125925--125962, 2025.
\newblock \doi{10.52202/085713-3786}.
\newblock URL \url{https://proceedings.neurips.cc/paper_files/paper/2025/hash/a4ca07aa108036f80cbb5b82285fd4b1-Abstract-Conference.html}.

\bibitem[Brown et~al.(2020)Brown, Mann, Ryder, Subbiah, Kaplan, Dhariwal, Neelakantan, Shyam, Sastry, Askell, Agarwal, Herbert-Voss, Krueger, Henighan, Child, Ramesh, Ziegler, Wu, Winter, Hesse, Chen, Sigler, Litwin, Gray, Chess, Clark, Berner, McCandlish, Radford, Sutskever, and Amodei]{brown2020languagemodelsfewshotlearners}
Brown, T.~B., Mann, B., Ryder, N., Subbiah, M., Kaplan, J., Dhariwal, P., Neelakantan, A., Shyam, P., Sastry, G., Askell, A., Agarwal, S., Herbert-Voss, A., Krueger, G., Henighan, T., Child, R., Ramesh, A., Ziegler, D.~M., Wu, J., Winter, C., Hesse, C., Chen, M., Sigler, E., Litwin, M., Gray, S., Chess, B., Clark, J., Berner, C., McCandlish, S., Radford, A., Sutskever, I., and Amodei, D.
\newblock Language models are few-shot learners.
\newblock In \emph{Advances in Neural Information Processing Systems}, volume~33, pp.\  1877--1901, 2020.
\newblock URL \url{https://proceedings.neurips.cc/paper/2020/hash/1457c0d6bfcb4967418bfb8ac142f64a-Abstract.html}.

\bibitem[Bulatov et~al.(2022)Bulatov, Kuratov, and Burtsev]{bulatov2022rmt}
Bulatov, A., Kuratov, Y., and Burtsev, M.
\newblock Recurrent memory transformer.
\newblock In \emph{Advances in Neural Information Processing Systems}, volume~35, pp.\  11079--11091, 2022.
\newblock URL \url{https://proceedings.neurips.cc/paper_files/paper/2022/hash/4eb447b973719c8f15ef821ff461287c-Abstract-Conference.html}.

\bibitem[Charakorn et~al.(2026)Charakorn, Cetin, Uesaka, and Lange]{charakorn2026doc}
Charakorn, R., Cetin, E., Uesaka, S., and Lange, R.~T.
\newblock {Doc-to-LoRA}: Learning to instantly internalize contexts.
\newblock In \emph{Proceedings of the 43rd International Conference on Machine Learning}, volume 306 of \emph{Proceedings of Machine Learning Research}, pp.\  12967--12997. PMLR, 2026.
\newblock URL \url{https://proceedings.mlr.press/v306/charakorn26a.html}.

\bibitem[Chen et~al.(2025)Chen, Fang, Xia, Liu, Van~Durme, Zettlemoyer, Gao, and Cheng]{chen2025generativeadapter}
Chen, T., Fang, H., Xia, P., Liu, X., Van~Durme, B., Zettlemoyer, L., Gao, J., and Cheng, H.
\newblock Generative adapter: Contextualizing language models in parameters with a single forward pass.
\newblock In \emph{International Conference on Learning Representations}, 2025.
\newblock URL \url{https://openreview.net/forum?id=bc3sUsS6ck}.

\bibitem[Chevalier et~al.(2023)Chevalier, Wettig, Ajith, and Chen]{chevalier2023autocompressors}
Chevalier, A., Wettig, A., Ajith, A., and Chen, D.
\newblock Adapting language models to compress contexts.
\newblock In \emph{Proceedings of the 2023 Conference on Empirical Methods in Natural Language Processing}, pp.\  3829--3846. Association for Computational Linguistics, 2023.
\newblock \doi{10.18653/v1/2023.emnlp-main.232}.
\newblock URL \url{https://aclanthology.org/2023.emnlp-main.232/}.

\bibitem[Chhikara et~al.(2025)Chhikara, Khant, Aryan, Singh, and Yadav]{chhikara2025mem0}
Chhikara, P., Khant, D., Aryan, S., Singh, T., and Yadav, D.
\newblock {Mem0}: Building production-ready {AI} agents with scalable long-term memory.
\newblock \emph{arXiv preprint arXiv:2504.19413}, 2025.
\newblock URL \url{https://arxiv.org/abs/2504.19413}.

\bibitem[Cho et~al.(2026)Cho, Chae, Orekondy, Park, Park, Kim, Behboodi, Hwang, and Yun]{cho2026mone}
Cho, W., Chae, K., Orekondy, T., Park, S., Park, H., Kim, J., Behboodi, A., Hwang, K., and Yun, S.
\newblock {MoNe}: Modular neural memory for efficient long context inference.
\newblock In \emph{ICML Workshop on Resource-Adaptive Foundation Model Inference (AdaptFM)}, 2026.
\newblock URL \url{https://openreview.net/forum?id=Cc4fa11JSz}.

\bibitem[Cobbe et~al.(2021)Cobbe, Kosaraju, Bavarian, Chen, Jun, Kaiser, Plappert, Tworek, Hilton, Nakano, Hesse, and Schulman]{cobbe2021gsm8k}
Cobbe, K., Kosaraju, V., Bavarian, M., Chen, M., Jun, H., Kaiser, {\L}., Plappert, M., Tworek, J., Hilton, J., Nakano, R., Hesse, C., and Schulman, J.
\newblock Training verifiers to solve math word problems.
\newblock \emph{arXiv preprint arXiv:2110.14168}, 2021.
\newblock URL \url{https://arxiv.org/abs/2110.14168}.

\bibitem[Dao \& Gu(2024)Dao and Gu]{dao2024mamba2}
Dao, T. and Gu, A.
\newblock Transformers are {SSM}s: Generalized models and efficient algorithms through structured state space duality.
\newblock In \emph{Proceedings of the 41st International Conference on Machine Learning}, volume 235 of \emph{Proceedings of Machine Learning Research}, pp.\  10041--10071. PMLR, 2024.
\newblock URL \url{https://proceedings.mlr.press/v235/dao24a.html}.

\bibitem[Das et~al.(2024)Das, Chaudhury, Nelson, Melnyk, Swaminathan, Dai, Lozano, Kollias, Chenthamarakshan, Navratil, Dan, and Chen]{das2024larimar}
Das, P., Chaudhury, S., Nelson, E., Melnyk, I., Swaminathan, S., Dai, S., Lozano, A., Kollias, G., Chenthamarakshan, V., Navratil, J., Dan, S., and Chen, P.-Y.
\newblock Larimar: Large language models with episodic memory control.
\newblock In \emph{Proceedings of the 41st International Conference on Machine Learning}, volume 235 of \emph{Proceedings of Machine Learning Research}, pp.\  10109--10126. PMLR, 2024.
\newblock URL \url{https://proceedings.mlr.press/v235/das24a.html}.

\bibitem[Dasigi et~al.(2021)Dasigi, Lo, Beltagy, Cohan, Smith, and Gardner]{dasigi2021qasper}
Dasigi, P., Lo, K., Beltagy, I., Cohan, A., Smith, N.~A., and Gardner, M.
\newblock A dataset of information-seeking questions and answers anchored in research papers.
\newblock In \emph{Proceedings of the 2021 Conference of the North American Chapter of the Association for Computational Linguistics: Human Language Technologies}, pp.\  4599--4610. Association for Computational Linguistics, 2021.
\newblock \doi{10.18653/v1/2021.naacl-main.365}.
\newblock URL \url{https://aclanthology.org/2021.naacl-main.365/}.

\bibitem[de~Sousa et~al.(2026)de~Sousa, Zeidler, Almeida-Filho, Shen, Luchetti, Simanian, Mardini, DeNardo, and Silva]{desousa2026prefrontal}
de~Sousa, A.~F., Zeidler, Z.~E., Almeida-Filho, D.~G., Shen, Y., Luchetti, A., Simanian, S., Mardini, M., DeNardo, L.~A., and Silva, A.~J.
\newblock The prefrontal cortex controls memory organization in the hippocampus.
\newblock \emph{Nature Neuroscience}, 29\penalty0 (5):\penalty0 1191--1202, 2026.
\newblock \doi{10.1038/s41593-026-02231-1}.

\bibitem[Dohare et~al.(2024)Dohare, Hernandez-Garcia, Lan, Rahman, Mahmood, and Sutton]{dohare2024loss}
Dohare, S., Hernandez-Garcia, J.~F., Lan, Q., Rahman, P., Mahmood, A.~R., and Sutton, R.~S.
\newblock Loss of plasticity in deep continual learning.
\newblock \emph{Nature}, 632\penalty0 (8026):\penalty0 768--774, 2024.
\newblock \doi{10.1038/s41586-024-07711-7}.

\bibitem[Eichenbaum(2017)]{eichenbaum2017prefrontal}
Eichenbaum, H.
\newblock Prefrontal--hippocampal interactions in episodic memory.
\newblock \emph{Nature Reviews Neuroscience}, 18\penalty0 (9):\penalty0 547--558, 2017.
\newblock \doi{10.1038/nrn.2017.74}.

\bibitem[Eyuboglu et~al.(2026)Eyuboglu, Ehrlich, Arora, Guha, Zinsley, Liu, Rudra, Zou, Mirhoseini, and R{\'e}]{eyuboglu2026cartridges}
Eyuboglu, S., Ehrlich, R., Arora, S., Guha, N., Zinsley, D., Liu, E., Rudra, A., Zou, J.~Y., Mirhoseini, A., and R{\'e}, C.
\newblock {Cartridges}: Lightweight and general-purpose long context representations via self-study.
\newblock In \emph{International Conference on Learning Representations}, 2026.
\newblock URL \url{https://openreview.net/forum?id=0k5w8O0SNg}.

\bibitem[French(1999)]{french1999catastrophic}
French, R.~M.
\newblock Catastrophic forgetting in connectionist networks.
\newblock \emph{Trends in Cognitive Sciences}, 3\penalty0 (4):\penalty0 128--135, 1999.
\newblock \doi{10.1016/S1364-6613(99)01294-2}.

\bibitem[Garcia et~al.(2026)Garcia, Liu, Junkins, Dugan, Zinsley, Eyuboglu, Rudra, and R{\'e}]{garcia2026mlps}
Garcia, R., Liu, J.~W., Junkins, R.~G., Dugan, O.~M., Zinsley, D., Eyuboglu, S., Rudra, A., and R{\'e}, C.
\newblock {MLP}s are {Hebbians}: Constructing efficient fact-storing {MLP}s for transformers.
\newblock In \emph{Third Conference on Language Modeling}, 2026.
\newblock URL \url{https://arxiv.org/abs/2607.10034}.

\bibitem[Ge et~al.(2024)Ge, Hu, Wang, Wang, Chen, and Wei]{ge2024icae}
Ge, T., Hu, J., Wang, L., Wang, X., Chen, S.-Q., and Wei, F.
\newblock In-context autoencoder for context compression in a large language model.
\newblock In \emph{International Conference on Learning Representations}, 2024.
\newblock URL \url{https://proceedings.iclr.cc/paper_files/paper/2024/hash/0b276510ec2d3f6613a8b60c41ff0438-Abstract-Conference.html}.

\bibitem[Geva et~al.(2021)Geva, Schuster, Berant, and Levy]{geva2021transformer}
Geva, M., Schuster, R., Berant, J., and Levy, O.
\newblock Transformer feed-forward layers are key-value memories.
\newblock In \emph{Proceedings of the 2021 Conference on Empirical Methods in Natural Language Processing}, pp.\  5484--5495. Association for Computational Linguistics, 2021.
\newblock \doi{10.18653/v1/2021.emnlp-main.446}.
\newblock URL \url{https://aclanthology.org/2021.emnlp-main.446/}.

\bibitem[Graves(2016)]{graves2016adaptive}
Graves, A.
\newblock Adaptive computation time for recurrent neural networks.
\newblock \emph{arXiv preprint arXiv:1603.08983}, 2016.
\newblock URL \url{https://arxiv.org/abs/1603.08983}.

\bibitem[Gu \& Dao(2024)Gu and Dao]{gu2024mamba}
Gu, A. and Dao, T.
\newblock {Mamba}: Linear-time sequence modeling with selective state spaces.
\newblock In \emph{First Conference on Language Modeling}, 2024.
\newblock URL \url{https://proceedings.colm.cc/paper_files/paper/2024/hash/12564fe3900e4e2cefb52d4b4ad40625-Abstract-Conference.html}.

\bibitem[Hao et~al.(2025)Hao, Sukhbaatar, Su, Li, Hu, Weston, and Tian]{hao2025training}
Hao, S., Sukhbaatar, S., Su, D., Li, X., Hu, Z., Weston, J., and Tian, Y.
\newblock Training large language models to reason in a continuous latent space.
\newblock In \emph{Second Conference on Language Modeling}, 2025.
\newblock URL \url{https://openreview.net/forum?id=Itxz7S4Ip3}.

\bibitem[He et~al.(2021)He, Neubig, and Berg-Kirkpatrick]{he-etal-2021-efficient}
He, J., Neubig, G., and Berg-Kirkpatrick, T.
\newblock Efficient nearest neighbor language models.
\newblock In \emph{Proceedings of the 2021 Conference on Empirical Methods in Natural Language Processing}, pp.\  5703--5714. Association for Computational Linguistics, 2021.
\newblock \doi{10.18653/v1/2021.emnlp-main.461}.
\newblock URL \url{https://aclanthology.org/2021.emnlp-main.461/}.

\bibitem[Hendrycks et~al.(2021)Hendrycks, Burns, Basart, Zou, Mazeika, Song, and Steinhardt]{hendrycks2021mmlu}
Hendrycks, D., Burns, C., Basart, S., Zou, A., Mazeika, M., Song, D., and Steinhardt, J.
\newblock Measuring massive multitask language understanding.
\newblock In \emph{International Conference on Learning Representations}, 2021.
\newblock URL \url{https://openreview.net/forum?id=d7KBjmI3GmQ}.

\bibitem[Hinton et~al.(2015)Hinton, Vinyals, and Dean]{hinton2015distilling}
Hinton, G., Vinyals, O., and Dean, J.
\newblock Distilling the knowledge in a neural network.
\newblock \emph{arXiv preprint arXiv:1503.02531}, 2015.
\newblock URL \url{https://arxiv.org/abs/1503.02531}.

\bibitem[Hinton \& Plaut(1987)Hinton and Plaut]{hinton1987using}
Hinton, G.~E. and Plaut, D.~C.
\newblock Using fast weights to deblur old memories.
\newblock In \emph{Proceedings of the Ninth Annual Conference of the Cognitive Science Society}, pp.\  177--186. Lawrence Erlbaum Associates, 1987.

\bibitem[Hooper et~al.(2024)Hooper, Kim, Mohammadzadeh, Mahoney, Shao, Keutzer, and Gholami]{hooper2024kvquant}
Hooper, C., Kim, S., Mohammadzadeh, H., Mahoney, M.~W., Shao, Y.~S., Keutzer, K., and Gholami, A.
\newblock {KVQuant}: Towards 10 million context length {LLM} inference with {KV} cache quantization.
\newblock In \emph{Advances in Neural Information Processing Systems}, volume~37, pp.\  1270--1303, 2024.
\newblock \doi{10.52202/079017-0040}.
\newblock URL \url{https://proceedings.neurips.cc/paper_files/paper/2024/hash/028fcbcf85435d39a40c4d61b42c99a4-Abstract-Conference.html}.

\bibitem[Hsieh et~al.(2024)Hsieh, Sun, Kriman, Acharya, Rekesh, Jia, Zhang, and Ginsburg]{hsieh2024ruler}
Hsieh, C.-P., Sun, S., Kriman, S., Acharya, S., Rekesh, D., Jia, F., Zhang, Y., and Ginsburg, B.
\newblock {RULER}: What's the real context size of your long-context language models?
\newblock In \emph{First Conference on Language Modeling}, 2024.
\newblock URL \url{https://openreview.net/forum?id=kIoBbc76Sy}.

\bibitem[Hu et~al.(2022)Hu, Shen, Wallis, Allen-Zhu, Li, Wang, Wang, and Chen]{hu2021lora}
Hu, E.~J., Shen, Y., Wallis, P., Allen-Zhu, Z., Li, Y., Wang, S., Wang, L., and Chen, W.
\newblock {LoRA}: Low-rank adaptation of large language models.
\newblock In \emph{International Conference on Learning Representations}, 2022.
\newblock URL \url{https://openreview.net/forum?id=nZeVKeeFYf9}.

\bibitem[Huh et~al.(2024)Huh, Cheung, Wang, and Isola]{huh2024platonic}
Huh, M., Cheung, B., Wang, T., and Isola, P.
\newblock Position: The {Platonic} representation hypothesis.
\newblock In \emph{Proceedings of the 41st International Conference on Machine Learning}, volume 235 of \emph{Proceedings of Machine Learning Research}, pp.\  20617--20642. PMLR, 2024.
\newblock URL \url{https://proceedings.mlr.press/v235/huh24a.html}.

\bibitem[Jaegle et~al.(2022)Jaegle, Borgeaud, Alayrac, Doersch, Ionescu, Ding, Koppula, Zoran, Brock, Shelhamer, H{\'e}naff, Botvinick, Zisserman, Vinyals, and Carreira]{jaegle2021perceiver}
Jaegle, A., Borgeaud, S., Alayrac, J.-B., Doersch, C., Ionescu, C., Ding, D., Koppula, S., Zoran, D., Brock, A., Shelhamer, E., H{\'e}naff, O.~J., Botvinick, M.~M., Zisserman, A., Vinyals, O., and Carreira, J.
\newblock {Perceiver IO}: A general architecture for structured inputs \& outputs.
\newblock In \emph{International Conference on Learning Representations}, 2022.
\newblock URL \url{https://openreview.net/forum?id=fILj7WpI-g}.

\bibitem[Jordan et~al.(2024)Jordan, Jin, Boza, You, Cesista, Newhouse, and Bernstein]{jordan2024muon}
Jordan, K., Jin, Y., Boza, V., You, J., Cesista, F., Newhouse, L., and Bernstein, J.
\newblock {Muon}: An optimizer for hidden layers in neural networks.
\newblock Blog post, 2024.
\newblock URL \url{https://kellerjordan.github.io/posts/muon/}.

\bibitem[Kandel(2001)]{kandel2001molecular}
Kandel, E.~R.
\newblock The molecular biology of memory storage: A dialogue between genes and synapses.
\newblock \emph{Science}, 294\penalty0 (5544):\penalty0 1030--1038, 2001.
\newblock \doi{10.1126/science.1067020}.

\bibitem[Kim \& Rush(2016)Kim and Rush]{kim2016sequence}
Kim, Y. and Rush, A.~M.
\newblock Sequence-level knowledge distillation.
\newblock In \emph{Proceedings of the 2016 Conference on Empirical Methods in Natural Language Processing}, pp.\  1317--1327. Association for Computational Linguistics, 2016.
\newblock \doi{10.18653/v1/D16-1139}.
\newblock URL \url{https://aclanthology.org/D16-1139/}.

\bibitem[{Kimi Team} et~al.(2025){Kimi Team}, Zhang, Lin, Yao, Hu, Meng, Liu, Men, Yang, et~al.]{kimiteam2025kimilinear}
{Kimi Team}, Zhang, Y., Lin, Z., Yao, X., Hu, J., Meng, F., Liu, C., Men, X., Yang, S., et~al.
\newblock {Kimi Linear}: An expressive, efficient attention architecture.
\newblock \emph{arXiv preprint arXiv:2510.26692}, 2025.
\newblock URL \url{https://arxiv.org/abs/2510.26692}.

\bibitem[Kirkpatrick et~al.(2017)Kirkpatrick, Pascanu, Rabinowitz, Veness, Desjardins, Rusu, Milan, Quan, Ramalho, Grabska-Barwinska, Hassabis, Clopath, Kumaran, and Hadsell]{kirkpatrick2017overcoming}
Kirkpatrick, J., Pascanu, R., Rabinowitz, N., Veness, J., Desjardins, G., Rusu, A.~A., Milan, K., Quan, J., Ramalho, T., Grabska-Barwinska, A., Hassabis, D., Clopath, C., Kumaran, D., and Hadsell, R.
\newblock Overcoming catastrophic forgetting in neural networks.
\newblock \emph{Proceedings of the National Academy of Sciences}, 114\penalty0 (13):\penalty0 3521--3526, 2017.
\newblock \doi{10.1073/pnas.1611835114}.

\bibitem[Ko{\v{c}}isk{\'y} et~al.(2018)Ko{\v{c}}isk{\'y}, Schwarz, Blunsom, Dyer, Hermann, Melis, and Grefenstette]{kocisky2018narrativeqa}
Ko{\v{c}}isk{\'y}, T., Schwarz, J., Blunsom, P., Dyer, C., Hermann, K.~M., Melis, G., and Grefenstette, E.
\newblock The {NarrativeQA} reading comprehension challenge.
\newblock \emph{Transactions of the Association for Computational Linguistics}, 6:\penalty0 317--328, 2018.
\newblock \doi{10.1162/tacl_a_00023}.
\newblock URL \url{https://aclanthology.org/Q18-1023/}.

\bibitem[Kumaran et~al.(2016)Kumaran, Hassabis, and McClelland]{kumaran2016learning}
Kumaran, D., Hassabis, D., and McClelland, J.~L.
\newblock What learning systems do intelligent agents need? {Complementary} learning systems theory updated.
\newblock \emph{Trends in Cognitive Sciences}, 20\penalty0 (7):\penalty0 512--534, 2016.
\newblock \doi{10.1016/j.tics.2016.05.004}.

\bibitem[Kuratov et~al.(2024)Kuratov, Bulatov, Anokhin, Rodkin, Sorokin, Sorokin, and Burtsev]{kuratov2024babilong}
Kuratov, Y., Bulatov, A., Anokhin, P., Rodkin, I., Sorokin, D., Sorokin, A., and Burtsev, M.
\newblock {BABILong}: Testing the limits of {LLM}s with long context reasoning-in-a-haystack.
\newblock In \emph{Advances in Neural Information Processing Systems}, volume~37, pp.\  106519--106554, 2024.
\newblock \doi{10.52202/079017-3381}.
\newblock URL \url{https://proceedings.neurips.cc/paper_files/paper/2024/hash/c0d62e70dbc659cc9bd44cbcf1cb652f-Abstract-Datasets_and_Benchmarks_Track.html}.
\newblock Datasets and Benchmarks Track.

\bibitem[Lei et~al.(2026)Lei, Zhang, Li, Wang, Fan, Liu, Liu, Ma, Chen, and Poria]{lei2026deltamem}
Lei, J., Zhang, D., Li, J., Wang, W., Fan, K., Liu, X., Liu, Q., Ma, X., Chen, B., and Poria, S.
\newblock {$\delta$}-mem: Efficient online memory for large language models.
\newblock In \emph{Advances in Neural Information Processing Systems}, volume~39, 2026.
\newblock URL \url{https://arxiv.org/abs/2605.12357}.

\bibitem[Li et~al.(2026{\natexlab{a}})Li, McLeish, Chen, Kalra, Chen, Gazizov, Morisetty, Kailkhura, Menon, Liu, Bartoldson, Goldstein, Lotfi, Goldblum, and Izmailov]{li2026end}
Li, A., McLeish, S., Chen, H., Kalra, N., Chen, Z., Gazizov, A., Morisetty, V. A. S.~K., Kailkhura, B., Menon, H., Liu, Z., Bartoldson, B.~R., Goldstein, T., Lotfi, S., Goldblum, M., and Izmailov, P.
\newblock End-to-end context compression at scale.
\newblock \emph{arXiv preprint arXiv:2606.09659}, 2026{\natexlab{a}}.
\newblock URL \url{https://arxiv.org/abs/2606.09659}.

\bibitem[Li et~al.(2026{\natexlab{b}})Li, Xue, Yang, Shi, Chen, Guan, Zhang, and Zhang]{li2026unseen}
Li, B., Xue, X., Yang, S., Shi, Y., Chen, X., Guan, Y., Zhang, Y., and Zhang, W.
\newblock The unseen bias: How norm discrepancy in pre-norm {MLLM}s leads to visual information loss.
\newblock In \emph{International Conference on Learning Representations}, 2026{\natexlab{b}}.
\newblock URL \url{https://arxiv.org/abs/2512.08374}.

\bibitem[Li et~al.(2026{\natexlab{c}})Li, Zhang, Jurayj, Wang, Jin, Farajtabar, Nalisnick, and Khashabi]{li2026selfcompact}
Li, T., Zhang, J., Jurayj, W., Wang, X., Jin, C., Farajtabar, M., Nalisnick, E., and Khashabi, D.
\newblock Self-compacting language model agents.
\newblock In \emph{Advances in Neural Information Processing Systems}, volume~39, 2026{\natexlab{c}}.
\newblock URL \url{https://arxiv.org/abs/2606.23525}.

\bibitem[Li \& Liang(2021)Li and Liang]{li2021prefixtuningoptimizingcontinuousprompts}
Li, X.~L. and Liang, P.
\newblock Prefix-tuning: Optimizing continuous prompts for generation.
\newblock In \emph{Proceedings of the 59th Annual Meeting of the Association for Computational Linguistics and the 11th International Joint Conference on Natural Language Processing (Volume 1: Long Papers)}, pp.\  4582--4597. Association for Computational Linguistics, 2021.
\newblock \doi{10.18653/v1/2021.acl-long.353}.
\newblock URL \url{https://aclanthology.org/2021.acl-long.353/}.

\bibitem[Lin et~al.(2025)Lin, Zettlemoyer, Ghosh, Yih, Markosyan, Berges, and O{\u{g}}uz]{lin2025continual}
Lin, J., Zettlemoyer, L., Ghosh, G., Yih, W.-t., Markosyan, A., Berges, V.-P., and O{\u{g}}uz, B.
\newblock Continual learning via sparse memory finetuning.
\newblock \emph{arXiv preprint arXiv:2510.15103}, 2025.
\newblock URL \url{https://arxiv.org/abs/2510.15103}.

\bibitem[Liu et~al.(2023)Liu, Li, Wu, and Lee]{liu2023visualinstructiontuning}
Liu, H., Li, C., Wu, Q., and Lee, Y.~J.
\newblock Visual instruction tuning.
\newblock In \emph{Advances in Neural Information Processing Systems}, volume~36, pp.\  34892--34916, 2023.
\newblock URL \url{https://proceedings.neurips.cc/paper_files/paper/2023/hash/6dcf277ea32ce3288914faf369fe6de0-Abstract-Conference.html}.

\bibitem[Loshchilov \& Hutter(2019)Loshchilov and Hutter]{loshchilov2019adamw}
Loshchilov, I. and Hutter, F.
\newblock Decoupled weight decay regularization.
\newblock In \emph{International Conference on Learning Representations}, 2019.
\newblock URL \url{https://openreview.net/forum?id=Bkg6RiCqY7}.

\bibitem[McClelland et~al.(1995)McClelland, McNaughton, and O'Reilly]{mcclelland1995there}
McClelland, J.~L., McNaughton, B.~L., and O'Reilly, R.~C.
\newblock Why there are complementary learning systems in the hippocampus and neocortex: Insights from the successes and failures of connectionist models of learning and memory.
\newblock \emph{Psychological Review}, 102\penalty0 (3):\penalty0 419--457, 1995.
\newblock \doi{10.1037/0033-295X.102.3.419}.

\bibitem[McCloskey \& Cohen(1989)McCloskey and Cohen]{mccloskey1989catastrophic}
McCloskey, M. and Cohen, N.~J.
\newblock Catastrophic interference in connectionist networks: The sequential learning problem.
\newblock In \emph{Psychology of Learning and Motivation}, volume~24, pp.\  109--165. Academic Press, 1989.
\newblock \doi{10.1016/S0079-7421(08)60536-8}.

\bibitem[Meng et~al.(2022)Meng, Bau, Andonian, and Belinkov]{meng2022locating}
Meng, K., Bau, D., Andonian, A., and Belinkov, Y.
\newblock Locating and editing factual associations in {GPT}.
\newblock In \emph{Advances in Neural Information Processing Systems}, volume~35, pp.\  17359--17372, 2022.
\newblock URL \url{https://proceedings.neurips.cc/paper_files/paper/2022/hash/6f1d43d5a82a37e89b0665b33bf3a182-Abstract-Conference.html}.

\bibitem[Munkhdalai et~al.(2024)Munkhdalai, Faruqui, and Gopal]{munkhdalai2024infini}
Munkhdalai, T., Faruqui, M., and Gopal, S.
\newblock Leave no context behind: Efficient infinite context transformers with {Infini-attention}.
\newblock \emph{arXiv preprint arXiv:2404.07143}, 2024.
\newblock URL \url{https://arxiv.org/abs/2404.07143}.

\bibitem[Nicholas \& Mattar(2026)Nicholas and Mattar]{nicholas2026episodic}
Nicholas, J. and Mattar, M.~G.
\newblock Episodic memory facilitates flexible decision-making via access to detailed events.
\newblock \emph{Nature Human Behaviour}, 10\penalty0 (4):\penalty0 760--776, 2026.
\newblock \doi{10.1038/s41562-025-02383-3}.

\bibitem[Nicholas et~al.(2022)Nicholas, Daw, and Shohamy]{nicholas2022uncertainty}
Nicholas, J., Daw, N.~D., and Shohamy, D.
\newblock Uncertainty alters the balance between incremental learning and episodic memory.
\newblock \emph{eLife}, 11:\penalty0 e81679, 2022.
\newblock \doi{10.7554/eLife.81679}.

\bibitem[{NVIDIA}(2026)]{nvidia2026nemotron35}
{NVIDIA}.
\newblock {Nemotron} 3.5 {Super} and {Lightning}: Open, efficient mixture-of-experts hybrid {Mamba-Transformer} models for agentic {AI}.
\newblock \emph{arXiv preprint arXiv:2610.38095}, 2026.
\newblock URL \url{https://arxiv.org/abs/2610.38095}.

\bibitem[Packer et~al.(2023)Packer, Wooders, Lin, Fang, Patil, Stoica, and Gonzalez]{packer2023memgpt}
Packer, C., Wooders, S., Lin, K., Fang, V., Patil, S.~G., Stoica, I., and Gonzalez, J.~E.
\newblock {MemGPT}: Towards {LLM}s as operating systems.
\newblock \emph{arXiv preprint arXiv:2310.08560}, 2023.
\newblock URL \url{https://arxiv.org/abs/2310.08560}.

\bibitem[Pan \& Behrouz(2026)Pan and Behrouz]{pan2026titanllama}
Pan, S. and Behrouz, A.
\newblock {Titan-Llama}: Retrofitting pre-trained {LLM}s with external neural memory modules.
\newblock \emph{arXiv preprint arXiv:2610.19210}, 2026.
\newblock URL \url{https://arxiv.org/abs/2610.19210}.

\bibitem[Pang et~al.(2022)Pang, Parrish, Joshi, Nangia, Phang, Chen, Padmakumar, Ma, Thompson, He, and Bowman]{pang2022quality}
Pang, R.~Y., Parrish, A., Joshi, N., Nangia, N., Phang, J., Chen, A., Padmakumar, V., Ma, J., Thompson, J., He, H., and Bowman, S.~R.
\newblock {QuALITY}: Question answering with long input texts, yes!
\newblock In \emph{Proceedings of the 2022 Conference of the North American Chapter of the Association for Computational Linguistics: Human Language Technologies}, pp.\  5336--5358. Association for Computational Linguistics, 2022.
\newblock \doi{10.18653/v1/2022.naacl-main.391}.
\newblock URL \url{https://aclanthology.org/2022.naacl-main.391/}.

\bibitem[Peng et~al.(2024)Peng, Quesnelle, Fan, and Shippole]{peng2024yarn}
Peng, B., Quesnelle, J., Fan, H., and Shippole, E.
\newblock {YaRN}: Efficient context window extension of large language models.
\newblock In \emph{International Conference on Learning Representations}, 2024.
\newblock URL \url{https://openreview.net/forum?id=wHBfxhZu1u}.

\bibitem[Rae et~al.(2020)Rae, Potapenko, Jayakumar, Hillier, and Lillicrap]{rae2020compressive}
Rae, J.~W., Potapenko, A., Jayakumar, S.~M., Hillier, C., and Lillicrap, T.~P.
\newblock Compressive transformers for long-range sequence modelling.
\newblock In \emph{International Conference on Learning Representations}, 2020.
\newblock URL \url{https://openreview.net/forum?id=SylKikSYDH}.

\bibitem[Rodkin et~al.(2024)Rodkin, Kuratov, Bulatov, and Burtsev]{rodkin2024armt}
Rodkin, I., Kuratov, Y., Bulatov, A., and Burtsev, M.
\newblock Associative recurrent memory transformer.
\newblock \emph{arXiv preprint arXiv:2407.04841}, 2024.
\newblock URL \url{https://arxiv.org/abs/2407.04841}.

\bibitem[Schlag et~al.(2021)Schlag, Irie, and Schmidhuber]{schlag2021fastweights}
Schlag, I., Irie, K., and Schmidhuber, J.
\newblock Linear transformers are secretly fast weight programmers.
\newblock In \emph{Proceedings of the 38th International Conference on Machine Learning}, volume 139 of \emph{Proceedings of Machine Learning Research}, pp.\  9355--9366. PMLR, 2021.
\newblock URL \url{https://proceedings.mlr.press/v139/schlag21a.html}.

\bibitem[Schmidhuber(1992)]{schmidhuber1992learning}
Schmidhuber, J.
\newblock Learning to control fast-weight memories: An alternative to dynamic recurrent networks.
\newblock \emph{Neural Computation}, 4\penalty0 (1):\penalty0 131--139, 1992.
\newblock \doi{10.1162/neco.1992.4.1.131}.

\bibitem[Scoville \& Milner(1957)Scoville and Milner]{scoville1957loss}
Scoville, W.~B. and Milner, B.
\newblock Loss of recent memory after bilateral hippocampal lesions.
\newblock \emph{Journal of Neurology, Neurosurgery, and Psychiatry}, 20\penalty0 (1):\penalty0 11--21, 1957.
\newblock \doi{10.1136/jnnp.20.1.11}.

\bibitem[Shao et~al.(2026)Shao, Shen, Yin, Li, Wang, Ivison, Poovendran, Lambert, Xiao, Lewis, Yih, Zettlemoyer, and Koh]{shao2026context}
Shao, R., Shen, S.~Z., Yin, J.~O., Li, Y., Wang, M., Ivison, H., Poovendran, R., Lambert, N., Xiao, T., Lewis, M., Yih, W.-t., Zettlemoyer, L., and Koh, P.~W.
\newblock Context language models.
\newblock \emph{arXiv preprint arXiv:2609.37725}, 2026.
\newblock URL \url{https://arxiv.org/abs/2609.37725}.

\bibitem[Shazeer(2020)]{shazeer2020glu}
Shazeer, N.
\newblock {GLU} variants improve {Transformer}.
\newblock \emph{arXiv preprint arXiv:2002.05202}, 2020.
\newblock URL \url{https://arxiv.org/abs/2002.05202}.

\bibitem[Shenfeld et~al.(2026)Shenfeld, Damani, H{\"u}botter, and Agrawal]{shenfeld2026self}
Shenfeld, I., Damani, M., H{\"u}botter, J., and Agrawal, P.
\newblock Self-distillation enables continual learning.
\newblock In \emph{Proceedings of the 43rd International Conference on Machine Learning}, volume 306 of \emph{Proceedings of Machine Learning Research}, pp.\  111542--111558. PMLR, 2026.
\newblock URL \url{https://proceedings.mlr.press/v306/shenfeld26a.html}.

\bibitem[Sun et~al.(2020)Sun, Wang, Liu, Miller, Efros, and Hardt]{sun2020test}
Sun, Y., Wang, X., Liu, Z., Miller, J., Efros, A.~A., and Hardt, M.
\newblock Test-time training with self-supervision for generalization under distribution shifts.
\newblock In \emph{Proceedings of the 37th International Conference on Machine Learning}, volume 119 of \emph{Proceedings of Machine Learning Research}, pp.\  9229--9248. PMLR, 2020.
\newblock URL \url{https://proceedings.mlr.press/v119/sun20b.html}.

\bibitem[Sun et~al.(2025)Sun, Li, Dalal, Xu, Vikram, Zhang, Dubois, Chen, Wang, Koyejo, Hashimoto, and Guestrin]{sun2025ttt}
Sun, Y., Li, X., Dalal, K., Xu, J., Vikram, A., Zhang, G., Dubois, Y., Chen, X., Wang, X., Koyejo, S., Hashimoto, T., and Guestrin, C.
\newblock Learning to ({Learn at Test Time}): {RNN}s with expressive hidden states.
\newblock In \emph{Proceedings of the 42nd International Conference on Machine Learning}, volume 267 of \emph{Proceedings of Machine Learning Research}, pp.\  57503--57522. PMLR, 2025.
\newblock URL \url{https://proceedings.mlr.press/v267/sun25h.html}.

\bibitem[Takehi et~al.(2026)Takehi, Teoh, Zhang, and Khattab]{takehi2026sparks}
Takehi, R., Teoh, J., Zhang, A., and Khattab, O.
\newblock Sparks of weight-space programming: {LLM}s can natively read \& write neural network weights.
\newblock alphaXiv preprint, 2026.
\newblock URL \url{https://www.alphaxiv.org/abs/2611.weight-space-programming}.

\bibitem[Tandon et~al.(2025)Tandon, Dalal, Li, Koceja, R{\o}d, Buchanan, Wang, Leskovec, Koyejo, Hashimoto, Guestrin, McCaleb, Choi, and Sun]{tandon2025ttte2e}
Tandon, A., Dalal, K., Li, X., Koceja, D., R{\o}d, M., Buchanan, S., Wang, X., Leskovec, J., Koyejo, S., Hashimoto, T., Guestrin, C., McCaleb, J., Choi, Y., and Sun, Y.
\newblock End-to-end test-time training for long context.
\newblock \emph{arXiv preprint arXiv:2512.23675}, 2025.
\newblock URL \url{https://arxiv.org/abs/2512.23675}.

\bibitem[Vaswani et~al.(2017)Vaswani, Shazeer, Parmar, Uszkoreit, Jones, Gomez, Kaiser, and Polosukhin]{vaswani2017attention}
Vaswani, A., Shazeer, N., Parmar, N., Uszkoreit, J., Jones, L., Gomez, A.~N., Kaiser, {\L}., and Polosukhin, I.
\newblock Attention is all you need.
\newblock In \emph{Advances in Neural Information Processing Systems}, volume~30, pp.\  5998--6008, 2017.
\newblock URL \url{https://proceedings.neurips.cc/paper/2017/hash/3f5ee243547dee91fbd053c1c4a845aa-Abstract.html}.

\bibitem[Wang et~al.(2025)Wang, Li, Song, Xu, Tang, Zhuge, Pan, Song, Li, Singh, Tran, Li, Ma, Zheng, Qian, Shao, Muennighoff, Zhang, Hui, Lin, Brennan, Peng, Ji, and Neubig]{wang2025openhands}
Wang, X., Li, B., Song, Y., Xu, F.~F., Tang, X., Zhuge, M., Pan, J., Song, Y., Li, B., Singh, J., Tran, H.~H., Li, F., Ma, R., Zheng, M., Qian, B., Shao, Y., Muennighoff, N., Zhang, Y., Hui, B., Lin, J., Brennan, R., Peng, H., Ji, H., and Neubig, G.
\newblock {OpenHands}: An open platform for {AI} software developers as generalist agents.
\newblock In \emph{International Conference on Learning Representations}, 2025.
\newblock URL \url{https://arxiv.org/abs/2407.16741}.

\bibitem[Wang et~al.(2024)Wang, Gao, Chen, Jiang, Li, Yang, Yin, Li, Li, Yin, Shang, and McAuley]{wang2024memoryllm}
Wang, Y., Gao, Y., Chen, X., Jiang, H., Li, S., Yang, J., Yin, Q., Li, Z., Li, X., Yin, B., Shang, J., and McAuley, J.
\newblock {MEMORYLLM}: Towards self-updatable large language models.
\newblock In \emph{Proceedings of the 41st International Conference on Machine Learning}, volume 235 of \emph{Proceedings of Machine Learning Research}, pp.\  50453--50466. PMLR, 2024.
\newblock URL \url{https://proceedings.mlr.press/v235/wang24s.html}.

\bibitem[Wei et~al.(2022)Wei, Wang, Schuurmans, Bosma, Ichter, Xia, Chi, Le, and Zhou]{wei2022chainofthought}
Wei, J., Wang, X., Schuurmans, D., Bosma, M., Ichter, B., Xia, F., Chi, E.~H., Le, Q.~V., and Zhou, D.
\newblock Chain-of-thought prompting elicits reasoning in large language models.
\newblock In \emph{Advances in Neural Information Processing Systems}, volume~35, pp.\  24824--24837, 2022.
\newblock URL \url{https://proceedings.neurips.cc/paper_files/paper/2022/hash/9d5609613524ecf4f15af0f7b31abca4-Abstract-Conference.html}.

\bibitem[Weller et~al.(2026)Weller, Boratko, Naim, and Lee]{weller2026theoreticallimitationsembeddingbasedretrieval}
Weller, O., Boratko, M., Naim, I., and Lee, J.
\newblock On the theoretical limitations of embedding-based retrieval.
\newblock In \emph{International Conference on Learning Representations}, 2026.
\newblock URL \url{https://arxiv.org/abs/2508.21038}.

\bibitem[Wu et~al.(2025)Wu, Wang, Yu, Zhang, Chang, and Yu]{wu2025longmemeval}
Wu, D., Wang, H., Yu, W., Zhang, Y., Chang, K.-W., and Yu, D.
\newblock {LongMemEval}: Benchmarking chat assistants on long-term interactive memory.
\newblock In \emph{International Conference on Learning Representations}, 2025.
\newblock URL \url{https://openreview.net/forum?id=pZiyCaVuti}.

\bibitem[Wu et~al.(2022)Wu, Rabe, Hutchins, and Szegedy]{wu2022memorizing}
Wu, Y., Rabe, M.~N., Hutchins, D., and Szegedy, C.
\newblock Memorizing transformers.
\newblock In \emph{International Conference on Learning Representations}, 2022.
\newblock URL \url{https://openreview.net/forum?id=TrjbxzRcnf-}.

\bibitem[Xiao et~al.(2024)Xiao, Tian, Chen, Han, and Lewis]{xiao2024streamingllm}
Xiao, G., Tian, Y., Chen, B., Han, S., and Lewis, M.
\newblock Efficient streaming language models with attention sinks.
\newblock In \emph{International Conference on Learning Representations}, 2024.
\newblock URL \url{https://openreview.net/forum?id=NG7sS51zVF}.

\bibitem[Yadav et~al.(2022)Yadav, Noble, Niemeyer, Terceros, Victor, Liston, and Rajasethupathy]{yadav2022prefrontal}
Yadav, N., Noble, C., Niemeyer, J.~E., Terceros, A., Victor, J., Liston, C., and Rajasethupathy, P.
\newblock Prefrontal feature representations drive memory recall.
\newblock \emph{Nature}, 608\penalty0 (7921):\penalty0 153--160, 2022.
\newblock \doi{10.1038/s41586-022-04936-2}.

\bibitem[Yang et~al.(2025{\natexlab{a}})Yang, Li, Yang, Zhang, Hui, Zheng, Yu, Gao, Huang, Lv, et~al.]{yang2025qwen3}
Yang, A., Li, A., Yang, B., Zhang, B., Hui, B., Zheng, B., Yu, B., Gao, C., Huang, C., Lv, C., et~al.
\newblock {Qwen3} technical report.
\newblock \emph{arXiv preprint arXiv:2505.09388}, 2025{\natexlab{a}}.
\newblock URL \url{https://arxiv.org/abs/2505.09388}.

\bibitem[Yang et~al.(2024{\natexlab{a}})Yang, Jimenez, Wettig, Lieret, Yao, Narasimhan, and Press]{yang2024sweagent}
Yang, J., Jimenez, C.~E., Wettig, A., Lieret, K., Yao, S., Narasimhan, K., and Press, O.
\newblock {SWE}-agent: Agent-computer interfaces enable automated software engineering.
\newblock In \emph{Advances in Neural Information Processing Systems}, volume~37, pp.\  50528--50652, 2024{\natexlab{a}}.
\newblock \doi{10.52202/079017-1601}.
\newblock URL \url{https://proceedings.neurips.cc/paper_files/paper/2024/hash/5a7c947568c1b1328ccc5230172e1e7c-Abstract-Conference.html}.

\bibitem[Yang et~al.(2025{\natexlab{b}})Yang, Lieret, Jimenez, Wettig, Khandpur, Zhang, Hui, Press, Schmidt, and Yang]{yang2025swesmith}
Yang, J., Lieret, K., Jimenez, C.~E., Wettig, A., Khandpur, K., Zhang, Y., Hui, B., Press, O., Schmidt, L., and Yang, D.
\newblock {SWE}-smith: Scaling data for software engineering agents.
\newblock In \emph{Advances in Neural Information Processing Systems}, volume~38, 2025{\natexlab{b}}.
\newblock URL \url{https://proceedings.neurips.cc/paper_files/paper/2025/hash/8b86cf5ace600c48fd188efbb8dedec8-Abstract-Datasets_and_Benchmarks_Track.html}.
\newblock Datasets and Benchmarks Track.

\bibitem[Yang et~al.(2024{\natexlab{b}})Yang, Wang, Zhang, Shen, and Kim]{yang2024deltanet}
Yang, S., Wang, B., Zhang, Y., Shen, Y., and Kim, Y.
\newblock Parallelizing linear transformers with the delta rule over sequence length.
\newblock In \emph{Advances in Neural Information Processing Systems}, volume~37, pp.\  115491--115522, 2024{\natexlab{b}}.
\newblock URL \url{https://proceedings.neurips.cc/paper_files/paper/2024/hash/d13a3eae72366e61dfdc7eea82eeb685-Abstract-Conference.html}.

\bibitem[Yang et~al.(2025{\natexlab{c}})Yang, Kautz, and Hatamizadeh]{yang2025gateddelta}
Yang, S., Kautz, J., and Hatamizadeh, A.
\newblock Gated delta networks: Improving {Mamba2} with delta rule.
\newblock In \emph{International Conference on Learning Representations}, 2025{\natexlab{c}}.
\newblock URL \url{https://proceedings.iclr.cc/paper_files/paper/2025/hash/4904fad153f6434a7bcf04465d4be2cc-Abstract-Conference.html}.

\bibitem[Yuan et~al.(2025)Yuan, Gao, Dai, Luo, Zhao, Zhang, Xie, Wei, Wang, Xiao, Wang, Ruan, Zhang, Liang, and Zeng]{yuan2025nsa}
Yuan, J., Gao, H., Dai, D., Luo, J., Zhao, L., Zhang, Z., Xie, Z., Wei, Y., Wang, L., Xiao, Z., Wang, Y., Ruan, C., Zhang, M., Liang, W., and Zeng, W.
\newblock Native sparse attention: Hardware-aligned and natively trainable sparse attention.
\newblock In \emph{Proceedings of the 63rd Annual Meeting of the Association for Computational Linguistics (Volume 1: Long Papers)}, pp.\  23078--23097. Association for Computational Linguistics, 2025.
\newblock \doi{10.18653/v1/2025.acl-long.1126}.
\newblock URL \url{https://aclanthology.org/2025.acl-long.1126/}.

\bibitem[Zhang et~al.(2026)Zhang, Kraska, and Khattab]{zhang2026recursive}
Zhang, A.~L., Kraska, T., and Khattab, O.
\newblock Recursive language models.
\newblock In \emph{Advances in Neural Information Processing Systems}, volume~39, 2026.
\newblock URL \url{https://openreview.net/forum?id=ColZtoh6As}.

\bibitem[Zhang \& Sennrich(2019)Zhang and Sennrich]{zhang2019root}
Zhang, B. and Sennrich, R.
\newblock Root mean square layer normalization.
\newblock In \emph{Advances in Neural Information Processing Systems}, volume~32, pp.\  12360--12371, 2019.
\newblock URL \url{https://proceedings.neurips.cc/paper_files/paper/2019/hash/1e8a19426224ca89e83cef47f1e7f53b-Abstract.html}.

\bibitem[Zhou et~al.(2023)Zhou, Lu, Mishra, Brahma, Basu, Luan, Zhou, and Hou]{zhou2023ifeval}
Zhou, J., Lu, T., Mishra, S., Brahma, S., Basu, S., Luan, Y., Zhou, D., and Hou, L.
\newblock Instruction-following evaluation for large language models.
\newblock \emph{arXiv preprint arXiv:2311.07911}, 2023.
\newblock URL \url{https://arxiv.org/abs/2311.07911}.

\bibitem[Zweiger et~al.(2026)Zweiger, Fu, Guo, and Kim]{zweiger2026fastkv}
Zweiger, A., Fu, X., Guo, H., and Kim, Y.
\newblock Fast {KV} compaction via attention matching.
\newblock In \emph{Proceedings of the 43rd International Conference on Machine Learning}, volume 306 of \emph{Proceedings of Machine Learning Research}, pp.\  169210--169239. PMLR, 2026.
\newblock URL \url{https://proceedings.mlr.press/v306/zweiger26a.html}.

\end{thebibliography}
